\documentclass{article}
\usepackage{iclr2027_conference,times}

\usepackage{amsmath,amsfonts,bm}

\def\eqref#1{equation~\ref{#1}}

\def\1{\bm{1}}

\DeclareMathAlphabet{\mathsfit}{\encodingdefault}{\sfdefault}{m}{sl}
\SetMathAlphabet{\mathsfit}{bold}{\encodingdefault}{\sfdefault}{bx}{n}

\usepackage[T1]{fontenc}
\usepackage[utf8]{inputenc}
\usepackage{microtype}
\usepackage{amsmath,amssymb,amsthm,mathtools}
\usepackage{graphicx}
\usepackage{booktabs}
\usepackage{array}
\usepackage{multirow}
\usepackage{caption}
\usepackage{subcaption}
\usepackage{hyperref}
\hypersetup{colorlinks=false,pdfborder={0 0 1},citebordercolor={0 1 0},linkbordercolor={0 1 0},urlbordercolor={0 1 0}}
\usepackage{url}
\usepackage{placeins}
\newcommand{\hivenovs}{HIVE-VS}
\newcommand{\hiveclsnovs}{HIVE-CLS-VS}

\title{HIVE: History-Initialized Visuomotor Evolution
with a Compact Visual Bottleneck for Robotic Manipulation}
\author{
Boyang Cai$^{1,*}$, Shihang Weng$^{1,2,*}$, Qiwei Liang$^1$, Xiangyu Chen$^1$, Zhengtu Liang$^{1,2}$ \\
\bfseries Wenjie Zhang$^1$, Yu Yan$^1$, Jiawei Li$^{1,2}$, Xinping Huang$^3$, Renjing Xu$^{1,\dagger}$ \\
$^1$The Hong Kong University of Science and Technology (Guangzhou) \\
$^2$Shenzhen University \\
$^3$GPUFree \\
$^*$Equal contribution \quad $^\dagger$Corresponding author
}

\iclrfinalcopy
\hypersetup{pdfauthor={Boyang Cai, Shihang Weng, Qiwei Liang, Xiangyu Chen, Zhengtu Liang, Wenjie Zhang, Yu Yan, Jiawei Li, Xinping Huang, Renjing Xu}}

\begin{document}
\makeatletter
\def\@textbottom{\ifnum\c@page=2\relax\vskip\z@\@plus.0001fil\fi}
\makeatother
\maketitle
\fancyhead{}
\renewcommand{\headrulewidth}{0pt}
\suppressfloats[t]

\begin{abstract}
World-action models jointly predict future actions and visual outcomes,
but noise-initialized generation can require costly iterative refinement.
While some policies initialize generation from semantically informative
priors, they predict actions alone without jointly forecasting visual outcomes.
We present HIVE (History-Initialized Visuomotor Evolution), a flow-matching
framework that uses historical actions and observed visual outcomes
as the starting state for joint future prediction. This structured prior
starts closer to the target than Gaussian noise, enabling more accurate
generation with fewer integration steps while retaining the predictive
visual supervision of world-action models. To keep joint modeling efficient,
we introduce an Action-Centric Visual Bottleneck (ACVB), a lightweight
28.5M-parameter compressor that reduces 196 frozen DINOv3 patch tokens
to very few compact, manipulation-informative tokens per frame. Dense-feature
and policy supervision preserve local interaction information in a shared
representation for history and future targets. Causal temporal attention
captures action--outcome dependencies. Across 18 RoboTwin tasks, six-step HIVE improves mean
success by 12.06 percentage points over its action-only prediction
variant, and by 13.84 and 9.34 points over six- and ten-step
noise-initialized variants, respectively. Compared with the ten-step
variant, it reduces mean inference latency by 56.3\% per eight-action
chunk. Using ACVB instead of global CLS features improves mean success
by 17.89 points over HIVE-CLS. It achieves 71\% mean success on five
real-world tasks, supporting effective and efficient history-initialized
visuomotor prediction.
\end{abstract}

\begin{figure*}[t]
\centering
\includegraphics[width=0.95\linewidth]{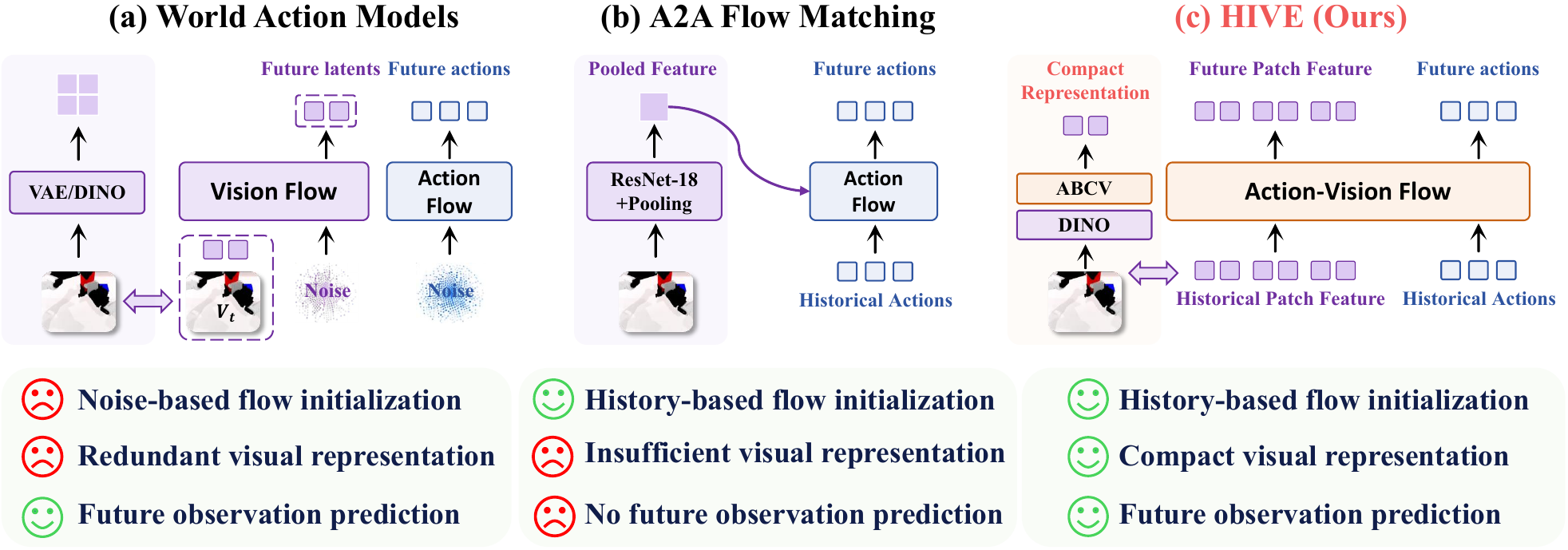}
\caption{
Comparison of generation strategies. (a) World-action models predict future actions and visual states from noise, often using many visual tokens with redundant information. (b) A2A initializes action generation from historical actions, conditioned on pooled visual features with limited spatial detail. (c) HIVE initializes joint visual--action generation from historical actions and compact, manipulation-relevant visual tokens produced by ACVB.
}
\label{fig:teaser}
\vspace{-6pt}
\end{figure*}

\section{Introduction}
\label{sec:intro}

World-action models (WAMs) couple action generation with future visual
prediction, learning how a scene evolves during robotic
interaction~\citep{li2025uva,kim2026cosmos,li2026causal}.
Many initialize the generated variables from noise and use observations
only as conditions. Yet executed actions and their observed outcomes
provide a structured record of ongoing interaction grounded in recent physical experience. An attempted grasp,
for example, may lift an object or leave it in place; the action alone
does not reveal which outcome occurred. Pairing actions with visual
responses exposes this distinction and the state from which subsequent
behavior must proceed. Can this history itself serve as the starting
state for generating future actions together with their visual outcomes?

Action-to-Action flow matching (A2A)~\citep{jia2026action} initializes
action generation from historical actions under visual conditioning,
exploiting temporal continuity to improve generation with fewer inference
steps, including high-quality single-step prediction. Its robot policy
predicts actions alone. Joint visual prediction adds supervision for the
environment's response, encouraging the learned dynamics to connect
robot behavior with scene changes and anticipate the consequences of subsequent actions. We extend this principle to a joint source and
target: historical actions paired with their observed visual outcomes
are transported toward future actions and visual states
(Fig.~\ref{fig:teaser}). A2A's frames-to-frames extension also improves
future-frame prediction over a matched regression baseline, providing
empirical precedent for history-initialized visual
prediction~\citep[Sec.~6]{jia2026action}.

Joint prediction requires visual features that are informative yet
compact. CLS tokens and average pooling can discard local interaction
details that are essential for precise grasping and manipulation~\citep{zhou2026patch,qian2024recasting}, whereas
reconstruction-oriented visual latents and dense patch sequences carry
substantial information and computational cost beyond what control may
require~\citep{li2025uva,lyu2026lda}. Representing both history and
future makes this token budget especially consequential. The desired
representation should preserve object--gripper relations and local
changes within a compact representation of both historical and future frames.

We propose \textbf{HIVE} (\textbf{H}istory-\textbf{I}nitialized
\textbf{V}isuomotor \textbf{E}volution), a flow-matching framework for
joint visual--action generation from interaction history. Its
\textbf{Action-Centric Visual Bottleneck (ACVB)} compresses frozen
DINOv3 patch features~\citep{simeoni2025dinov3} into a small set of learned
tokens per frame. Dense-feature supervision and policy objectives train these
tokens to retain manipulation-relevant information, providing a shared
representation for historical inputs and future targets without image
reconstruction. HIVE interleaves each action with its subsequent visual
observation and transports this sequence toward the joint future.
Causal temporal attention preserves action--outcome ordering while all
future positions are refined in parallel, without autoregressive rollout.
History provides a starting point closer to the future target, reducing
the refinement needed for accurate generation. In our experiments, six-step
HIVE outperforms noise initialization even with ten steps, while reducing
inference latency (Sec.~\ref{sec:history_initialization}).

We evaluate HIVE on 18 RoboTwin tasks with third-person single-arm Franka
and egocentric dual-arm ARX-X5 robots, and five real-world tasks. Ablations
examine visual prediction, history initialization, visual compression,
and causal interaction. Our contributions are:

\noindent\textbf{History-initialized joint generation.}
We introduce HIVE, which transports historical actions and their observed
visual outcomes toward joint future trajectories, enabling effective and
efficient generation. Causal attention preserves temporal ordering between
interleaved modalities.

\noindent\textbf{Compact, task-adaptive visual representation.}
We develop ACVB to compress dense pretrained features into a small token
set shared by history and future prediction. Dense-feature and policy
supervision retain local interaction information without image reconstruction.

\noindent\textbf{Evaluation across robot configurations.}
We evaluate HIVE on 18 simulated and five real-world tasks spanning
single-arm and bimanual manipulation. Controlled ablations examine visual
supervision, history initialization, token compression, and causal attention across both robot configurations.

\section{Related Work}
\label{sec:related_work}

\subsection{World-Action Models for Robotic Manipulation}

Beyond action-focused visuomotor imitation
\citep{florence2022implicit,shafiullah2022behavior,zhao2023learning,wang2023mimicplay,ze2024diffusion,liang2026bootstrap,cai2026beyond},
world-action models use future visual prediction to support
control~\citep{kim2026cosmos,li2026causal,ye2026world}.
Video-based planners recover actions through inverse
dynamics~\citep{du2023learning,zhou2024robodreamer}, while joint models
predict actions alongside observations~\citep{wu2024unleashing,cen2025worldvla,cheang2024gr,xu2026futurevla}.
UVA~\citep{li2025uva} predicts future observations and actions from
historical observations and actions, whereas UWM~\citep{zhu2025unified}
couples video and action diffusion for pretraining on robotic datasets;
other approaches exploit training-time video supervision~\citep{yuan2026fast}
or unify policy, dynamics, and visual forecasting~\citep{lyu2026lda}.
HIVE initializes joint generation from observed interactions to predict future actions and visual outcomes.

\subsection{Informed Initialization for Generative Policies}

Diffusion Policy~\citep{chi2025diffusion} and
$\pi_0$~\citep{black2024pi_0} generate actions from noise using diffusion
and flow matching, respectively. Informed initialization replaces noise
with structured inputs: VITA~\citep{gao2026vita} transports visual
representations into action latents, while A2A~\citep{jia2026action}
initializes from historical proprioceptive sequences under visual
conditioning. HIVE extends this idea to joint visual--action transport,
using both historical actions and observed outcomes as the source and
predicting future behavior together with the resulting visual changes.

\subsection{Visual Representations and Token Compression for Robot Control}

Visual pretraining supplies language--image~\citep{radford2021learning,zhai2023sigmoid},
video-predictive~\citep{bardes2024revisiting}, and dense
image priors~\citep{simeoni2025dinov3} for control.
Patch Policy~\citep{zhou2026patch} and SOFT~\citep{qian2024recasting}
report limitations of CLS tokens and global average pooling for spatially
precise control. They retain patch-level or object-centric information,
while DVK~\citep{chang2025generalizable} extracts semantic keypoints from
DINO patches to improve generalization to unseen objects;
TokenLearner~\citep{ryoo2021tokenlearner} and RT-1~\citep{brohan2022rt}
aggregate spatial features, while VLA-Pruner~\citep{liu2025vla} selects
tokens by semantic and action relevance. ACVB uses dense-feature and policy supervision to learn shared compact DINOv3
tokens for both historical observations and future visual targets.

\section{Preliminary}
\label{sec:preliminary}

\paragraph{Notation and flow matching.}
Let $V_t$ denote the visual representation of $I_t$, observed before
executing $a_t$; the resulting observation is $I_{t+1}$. We use
$H$ historical steps to predict the next $F$ steps. Following the notation in Method, $Z^F$ denotes a
future target representation. Given a source $Z^S$ of the same
shape and optional conditioning information $\mathcal{C}$, flow
matching~\citep{lipman2022flow} defines an interpolated state and its target velocity as
\begin{equation}
Z_\tau = (1-\tau)Z^S + \tau Z^F, \qquad V_\tau^* = Z^F-Z^S,
\label{eq:prelim_path}
\end{equation}
where $\tau\sim\mathcal{U}(0,1)$ is flow time, distinct from
interaction time $t$. The training objective is
\begin{equation}
\mathcal{L}_{FM}
=\mathbb{E}\!\left[
\left\|f_\theta(Z_\tau,\tau,\mathcal{C})
-(Z^F-Z^S)\right\|_2^2
\right],
\label{eq:prelim_fm}
\end{equation}
with expectation over training pairs and flow time.
Inference integrates
$dZ_\tau/d\tau=f_\theta(Z_\tau,\tau,\mathcal{C})$
from $Z_0=Z^S$ to obtain the predicted terminal state
$\hat{Z}^F$.

\paragraph{Noise-initialized world-action prediction.}
WAMs connect action prediction with future visual
prediction~\citep{li2025uva,lyu2026lda}. UVA conditions future video and
action prediction on observed interaction history, using separate diffusion
heads. The following shared-flow formulation abstracts noise-initialized
joint prediction rather than reproducing a specific model architecture. Let $Z_A^{gt}$ and $Z_V^{gt}$ denote the encoded
future action and visual targets. The joint state is generated from noise under historical conditioning:
\begin{equation}
Z^S=\epsilon,\quad \epsilon\sim\mathcal{N}(0,I),\quad
Z^F=(Z_A^{gt},Z_V^{gt}),\quad \mathcal{C}=H_t.
\label{eq:prelim_wam}
\end{equation}
where $H_t=\{(a_i,V_{i+1})\}_{i=t-H}^{t-1}$ is the available
interaction history, and the pair denotes a joint state without
prescribing its token ordering. Both interpolated modalities
enter the predictor and receive velocity updates; historical
inputs condition the flow from the Gaussian source, with interpolation
$Z_\tau=(1-\tau)\epsilon+\tau Z^F$ between noise and the joint future target.

\paragraph{Action-to-action flow matching.}
A2A~\citep{jia2026action} replaces noise with encoded historical actions
and transports them toward future action latents, conditioned on observed visual features:
\begin{equation}
Z^S=Z_A^H=E_a(A_{t-H:t-1}),\quad
Z^F=Z_A^{gt}=E_a(A_{t:t+F-1}^{gt}),\quad
\mathcal{C}=C_t^V=E_{\mathrm{vis}}(I_{\leq t}).
\label{eq:prelim_a2a}
\end{equation}
where $E_{\mathrm{vis}}$ aggregates the available historical
images into a global visual condition. This condition modulates
the velocity network through adaptive layer normalization
(AdaLN), also used in robotic diffusion
Transformers~\citep{dasari2025ingredients}, in its AdaLN-MLP blocks. Thus, the transported state
contains action latents, while vision guides the flow without
being predicted. The terminal action latent is decoded as
$\hat{A}_{t:t+F-1}=D_a(\hat{Z}_A^F)$.
Our method instead sets $Z^S=Z^H$ to the joint visual--action
history and retains a joint future target $Z^F$, without an additional
conditioning input, so observed interactions directly initialize the generated trajectory.

\section{Method}
\label{sec:method}

\subsection{Overview}
\label{sec:overview}

\begin{figure*}[t]
\centering
\includegraphics[width=\linewidth]{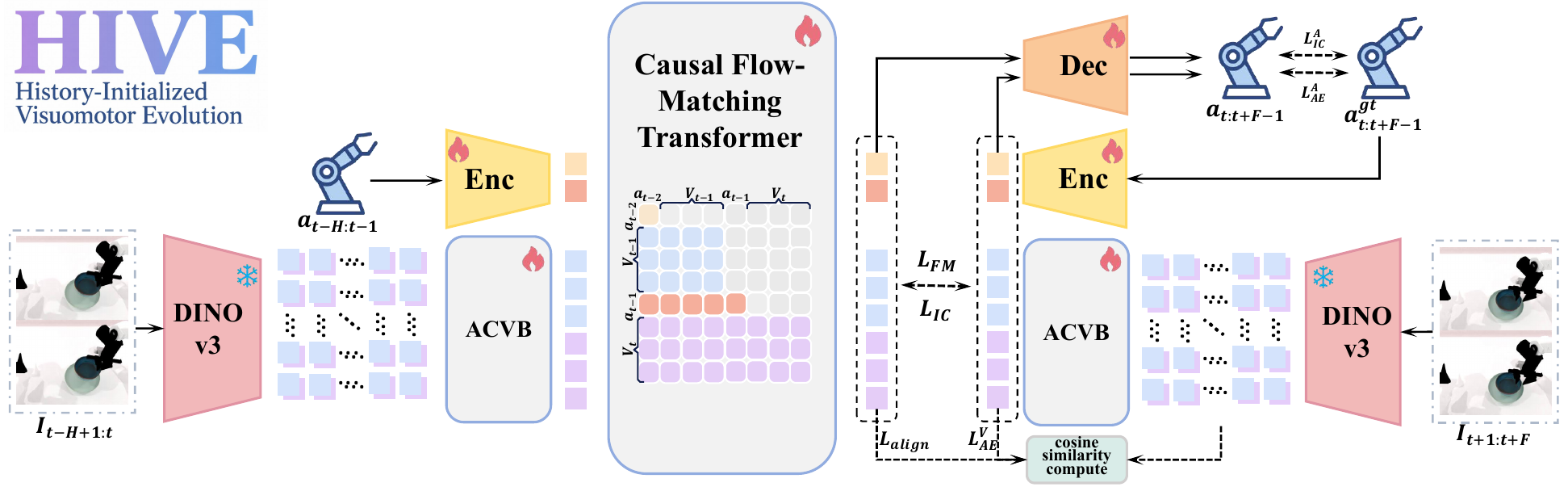}
\caption{
Overview of HIVE, illustrated with $H=F=2$ for clarity
(experiments use $H=F=8$ unless otherwise specified). Frozen DINOv3 features are compressed by ACVB and
interleaved with action embeddings. The causal flow-matching Transformer
transports the historical sequence toward joint future visual--action
latents. Action reconstruction, visual alignment, and inference consistency
objectives supervise the shared representation and its decoded actions.
}
\label{fig:overview}
\end{figure*}

HIVE transports interaction history toward future actions and visual states
(Fig.~\ref{fig:overview}). At time $t$, the robot observes $I_t$, executes
$a_t$, and receives $I_{t+1}$.
We denote a single action by $a_i$, an action chunk by
$A_{i:j}=[a_i,\ldots,a_j]$, and the history and future horizons by $H$ and
$F$. With action embeddings $z_i^a=E_a(a_i)$ and visual token blocks
$Z_i^V$ representing $I_i$, the source and target sequences are
\begin{equation}
X^H=[z^a_{t-H},Z^V_{t-H+1},\ldots,z^a_{t-1},Z^V_t],\qquad X^F=[z^a_t,Z^V_{t+1},\ldots,z^a_{t+F-1},Z^V_{t+F}].
\label{eq:joint_sequences}
\end{equation}
Each action precedes its observed outcome: history ends at $I_t$, and
future prediction begins with $a_t$ and $I_{t+1}$. We use $H=F=8$,
giving source and target matching shapes and transition ordering.

\subsection{Action-Centric Visual Bottleneck}
\label{sec:acvb}

Frozen DINOv3~\citep{simeoni2025dinov3} provides pretrained visual priors
and native tokens compatible with our Transformer. We first represent
each frame by its global CLS token, yielding HIVE-CLS
(Appendix~\ref{sec:HIVE_cls}). However, Sec.~\ref{sec:acvb_experiment}
shows that this frozen global representation has weaker correspondence
with manipulation-relevant regions and lower downstream task success.

To retain richer local information with few tokens, we introduce ACVB,
a trainable Transformer that maps each image's $P=196$ patch features to
$M$ compact tokens, using $M=3$ in our experiments:
The token-count choice is supported by the visual and task-level ablation
in Appendix~\ref{sec:token_ablation}.
\begin{equation}
P_i=E_{\mathrm{DINO}}^{patch}(I_i)\in\mathbb{R}^{P\times768},\qquad
Z_i^V=E_{\mathrm{ACVB}}(P_i)\in\mathbb{R}^{M\times768}.
\label{eq:acvb_tokens}
\end{equation}
A shared ACVB encodes history and future targets. Dense-feature and policy
supervision preserve local information and adapt the tokens to manipulation without pixel reconstruction.

\subsection{History-Aware Flow Matching}
\label{sec:flow_matching}

The action encoder maps each $a_i\in\mathbb{R}^{D_a}$ to the visual
token dimension. Let $Z_H=X^H$ and $Z_F=X^F$; each contains $H(1+M)$
tokens when $H=F$. HIVE instantiates the flow in
Eqs.~\ref{eq:prelim_path}--\ref{eq:prelim_fm} with source $Z^S=Z_H$,
and target $Z^F=Z_F$. The velocity field $f_\theta(Z_\tau,\tau)$ uses
history in the transported state, with no language or separate condition.
It learns the velocity $Z_F-Z_H$ along the history-to-future interpolation
between paired visual--action sequences of matching length.

Causal attention over the interpolated sequence permits preceding
transitions and interaction within each visual block, but prevents an
action token from accessing its subsequent observation. This preserves
temporal action--outcome dependencies while refining all future positions
in parallel. At inference, ODE integration from $Z_0=Z_H$ yields
the terminal state $\hat{Z}_F$. Its action tokens are decoded as
$\hat{a}_{t+i}=D_a(\hat{z}_{t+i}^a)$ for $i=0,\ldots,F-1$;
its visual blocks predict $I_{t+1:t+F}$ in feature space.

\subsection{Training Objectives}
\label{sec:training}
\label{sec:objectives}

We jointly train the encoders, flow Transformer, and action decoder with the combined objective:
\begin{equation}
\begin{aligned}
\mathcal{L}_{HIVE}={}&\lambda_{FM}(\mathcal{L}_{FM}^{A}+\mathcal{L}_{FM}^{V})
+\lambda_{AE}^{A}\mathcal{L}_{AE}^{A}
+\lambda_{AE}^{V}\mathcal{L}_{AE}^{V}\\
&+\lambda_{IC}(\mathcal{L}_{IC}^{A}+\mathcal{L}_{IC}^{V})
+\lambda_{align}\mathcal{L}_{align}.
\end{aligned}
\label{eq:hive_objective}
\end{equation}
Here $\mathcal{L}_{FM}^{A}$ and $\mathcal{L}_{FM}^{V}$ are the action
and visual components of Eq.~\ref{eq:prelim_fm}.
Action reconstruction $\mathcal{L}_{AE}^{A}$ applies an $L_1$ loss to
$D_a(E_a(A^{gt}))$ and $A^{gt}=A_{t:t+F-1}^{gt}$.

For visual supervision, each frozen target patch is matched to its most
cosine-similar compact token. The mean mismatch supervises both predicted
visual tokens ($\mathcal{L}_{align}$) and target-side ACVB outputs
($\mathcal{L}_{AE}^{V}$). The latter constrains compression to preserve
dense feature information, while allowing token specialization; it does
not require exact patch or image reconstruction. Both branches share ACVB,
with gradients updating the shared compressor while the DINOv3 backbone remains frozen.

Following A2A~\citep{jia2026action}, inference consistency supervises
the ODE-integrated endpoint: $\mathcal{L}_{IC}^{A}$ aligns inferred
actions with ground truth in both latent and decoded action spaces,
while $\mathcal{L}_{IC}^{V}$ aligns inferred visual tokens with compact
ACVB targets. Appendix~\ref{sec:objective_details} gives the complete
loss definitions.

\section{Experiments}
\label{sec:experiments}

\subsection{Experimental Setup}
\label{sec:setup}

We evaluate 18 RoboTwin~\citep{chen2025robotwin} tasks: 12 single-arm
Franka tasks with a third-person camera and six distinct bimanual ARX-X5
tasks with an egocentric camera. For each Franka task, we use 50 clean
demonstrations and 100 evaluation trials, varying scene configurations
between training and testing. Five real-world tasks cover dual-arm ARX A5
and single-arm Franka robots. Methods share training data, epochs,
observation/action horizons, and evaluation protocols unless specified;
experiments use one RTX 4090 GPU (24 GB).

Baselines span diffusion (DP), noise-initialized flow (FM-N6/N10), and
history-initialized action generation (A2A), alongside VITA, Patch Policy,
and HIVE-CLS. FM-N6/N10 use A2A's backbone and action encoder, with
historical action and visual features as adaLN conditions; 6/10 denotes
training-time consistency integration steps. Ablations isolate visual
supervision, initialization, representation, and temporal attention.
Appendix~\ref{sec:additional_results} reports their detailed per-task results.

\subsection{Main Results}
\label{sec:main_results}

\begin{table}[t]
\centering
\caption{Success rates (\%) on 18 RoboTwin tasks. Bold and underline mark the best and second-best values per row,
including ties. Mean averages all 18 tasks.}
\label{tab:main_results}
\footnotesize
\setlength{\tabcolsep}{2.5pt}
\renewcommand{\arraystretch}{0.90}
\resizebox{0.92\linewidth}{!}{%
\begin{tabular}{l*{8}{c}}
\toprule
Task & DP & VITA & Patch Policy & FM-N6 & FM-N10 & A2A & HIVE-CLS & HIVE \\
\midrule
\multicolumn{9}{l}{\textit{Franka: third-person}} \\
Adjust Bottle & 44 & 72 & 61 & \underline{90} & 86 & 78 & 83 & \textbf{93} \\
Beat Block Hammer & 0 & 4 & \underline{46} & 0 & 0 & 21 & 35 & \textbf{75} \\
Click Alarmclock & 44 & 38 & \underline{58} & 46 & 46 & 55 & \underline{58} & \textbf{92} \\
Click Bell & 37 & 18 & 42 & 53 & 56 & 45 & \underline{57} & \textbf{89} \\
Open Laptop & 10 & 37 & 0 & 36 & 53 & 51 & \underline{58} & \textbf{61} \\
Place Shoe & 0 & 0 & 1 & 3 & 2 & 0 & \underline{10} & \textbf{15} \\
Place Empty Cup & 1 & 0 & 0 & 1 & 0 & 2 & \underline{5} & \textbf{23} \\
Move Playing Card Away & 2 & 18 & 18 & 10 & 18 & \underline{23} & 22 & \textbf{47} \\
Press Stapler & 9 & \underline{49} & 25 & \underline{49} & 41 & 41 & 21 & \textbf{71} \\
Turn Switch & 13 & 36 & \underline{49} & 25 & 31 & 25 & 29 & \textbf{51} \\
Rotate QR Code & 0 & 29 & 0 & 20 & 17 & \underline{34} & 32 & \textbf{40} \\
Place Object Stand & 0 & 6 & 8 & 21 & 24 & \textbf{31} & 15 & \underline{28} \\
\midrule
\multicolumn{9}{l}{\textit{ARX-X5: egocentric}} \\
Grab Roller & 3 & 53 & \underline{72} & 19 & 42 & 66 & 68 & \textbf{98} \\
Handover Block & 0 & 0 & 18 & 5 & 2 & 4 & \underline{21} & \textbf{25} \\
Place Container Plate & 7 & 38 & 53 & \underline{67} & 52 & 63 & \underline{67} & \textbf{71} \\
Place Burger Fries & 0 & 30 & 24 & 13 & 18 & 23 & \underline{39} & \textbf{45} \\
Move Can Pot & 8 & 29 & \textbf{39} & 29 & 29 & 18 & 35 & \underline{38} \\
Stack Bowls Two & 0 & \underline{62} & 54 & 7 & 52 & 56 & 50 & \textbf{65} \\
\midrule
Mean & 9.89 & 28.83 & 31.56 & 27.44 & 31.61 & 35.33 & \underline{39.17} & \textbf{57.06} \\
\bottomrule
\end{tabular}}
\end{table}

Table~\ref{tab:main_results} compares eight policies across 18 tasks.
HIVE achieves 57.06\% mean success, exceeding HIVE-CLS (39.17\%) and
the strongest non-HIVE baseline, A2A (35.33\%), by 17.89 and 21.72
percentage points. HIVE ranks first on 16 tasks and second on the other
two, showing gains across both robot--camera configurations rather
than a small subset of tasks.

The advantage spans generation paradigms: DP reaches 9.89\%, while
noise-initialized FM-N6/N10 reach 27.44\%/31.61\%. Increasing consistency
integration steps improves the latter baseline but remains below HIVE.
Patch Policy~\citep{zhou2026patch} also compresses DINOv3 patch-level features, but achieves 31.56\% mean success versus 57.06\% for HIVE across the 18 tasks.
The HIVE--HIVE-CLS gap further supports using adaptable spatial tokens
within joint prediction. These comparisons motivate the controlled
ablations below, which separate visual supervision, initialization,
representation, and temporal attention.

The lightweight HIVE-small variant achieves 52.11\% with 22.69M trainable
parameters, 76.44\% fewer than HIVE and 9.17M fewer than VITA, the
next-smallest model with reported counts. On the six ARX-X5 tasks its
55.17\% mean remains close to HIVE's 57.00\%. Detailed results and
parameter comparisons appear in Appendices~\ref{sec:model_architectures}
and~\ref{sec:lightweight_results}. Appendix~\ref{sec:runtime_efficiency}
also reports latency and memory: HIVE-small lowers peak allocated memory
by 36.2\% with DINOv3, with slightly lower inference latency.

\subsection{Does Visual Supervision Improve Action Generation?}
\label{sec:joint_prediction}

\begin{figure}[htbp]
\centering
\begin{minipage}[b]{0.46\linewidth}
\centering
\includegraphics[width=\linewidth]{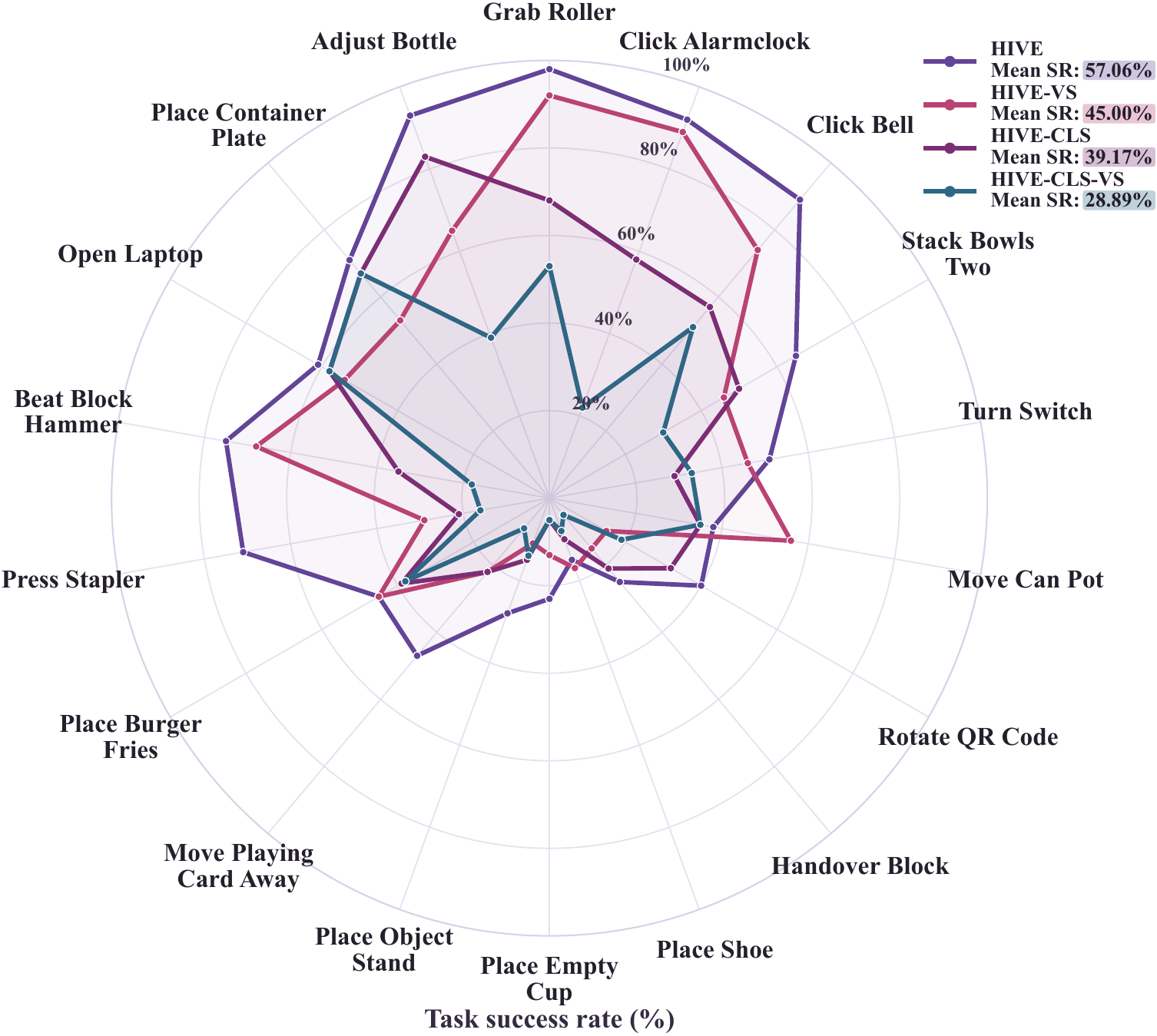}
\caption{Visual-supervision ablation across all 18 RoboTwin tasks.
\hivenovs{} and \hiveclsnovs{} remove visual supervision from HIVE
and HIVE-CLS, respectively.}
\label{fig:visual_supervision}
\end{minipage}\hfill
\begin{minipage}[b]{0.51\linewidth}
\centering
\includegraphics[width=\linewidth]{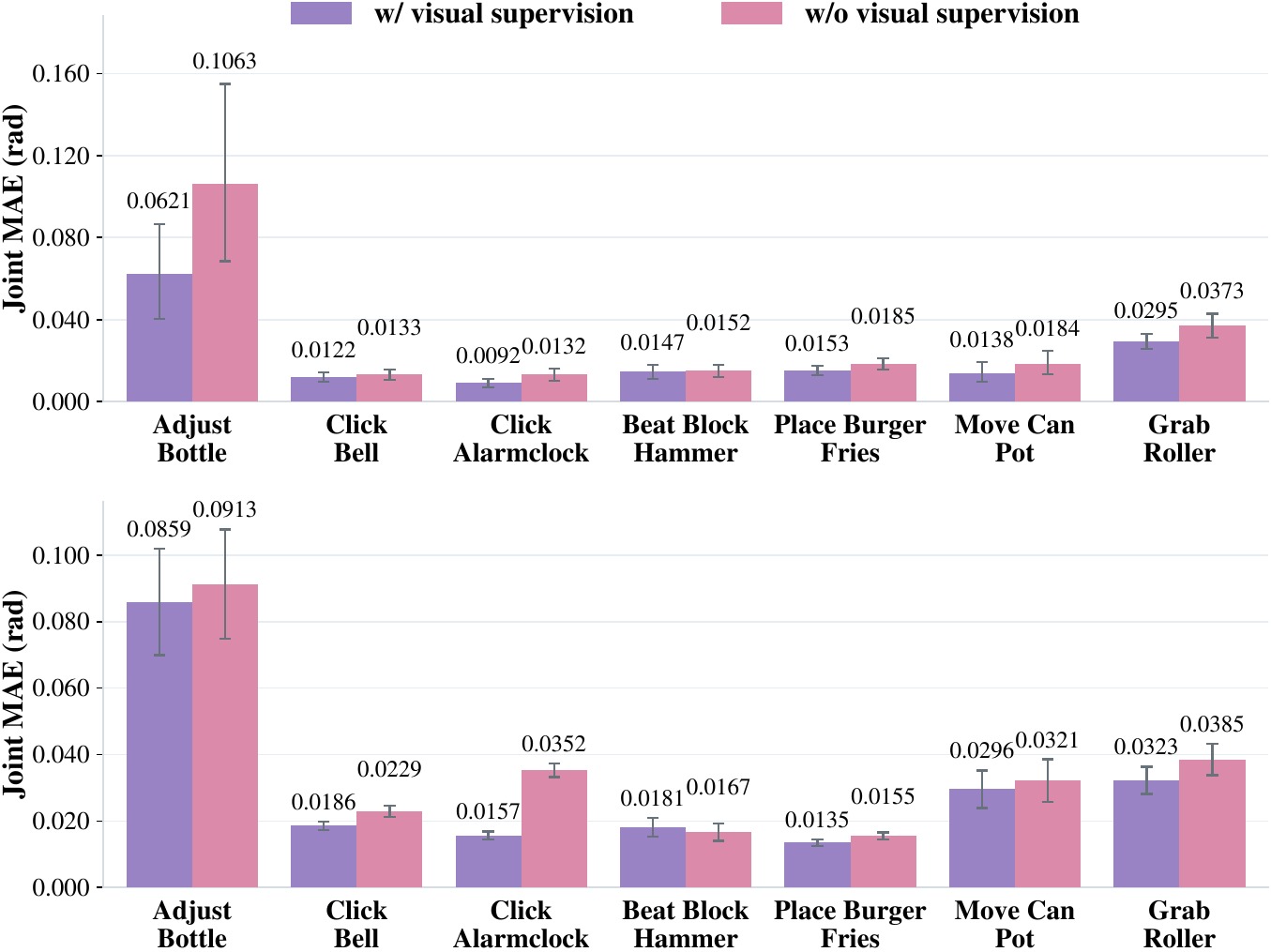}
\caption{OOD joint-action MAE on seven tasks. Top: HIVE versus
\hivenovs{}. Bottom: HIVE-CLS versus \hiveclsnovs{}. The first four tasks use Franka and the 
the last three use ARX-X5. }
\label{fig:action_mae}
\end{minipage}
\end{figure}

\textbf{\hivenovs{}} and \textbf{\hiveclsnovs{}} retain their parent
architectures and historical visual inputs but predict only action
velocities. They remove visual flow, consistency, and alignment losses,
including target-side ACVB reconstruction, while retaining all action
objectives. Visual supervision raises 18-task mean success from 45.00\%
to 57.06\% for HIVE and from 28.89\% to 39.17\% for HIVE-CLS
(Fig.~\ref{fig:visual_supervision}).

Using checkpoints from the same training epoch, we measure OOD joint-action
MAE on four Franka and three ARX-X5 tasks (Fig.~\ref{fig:action_mae}).
Visual supervision reduces error on all seven tasks for HIVE and six for
HIVE-CLS. This supports future visual supervision as a useful
training signal for control under domain shift.

\subsection{Why Does History Initialization Improve Flow Matching?}
\label{sec:history_initialization}

\begin{figure}[htbp]
\centering
\begin{minipage}[b]{0.40\linewidth}
\centering
\includegraphics[width=\linewidth]{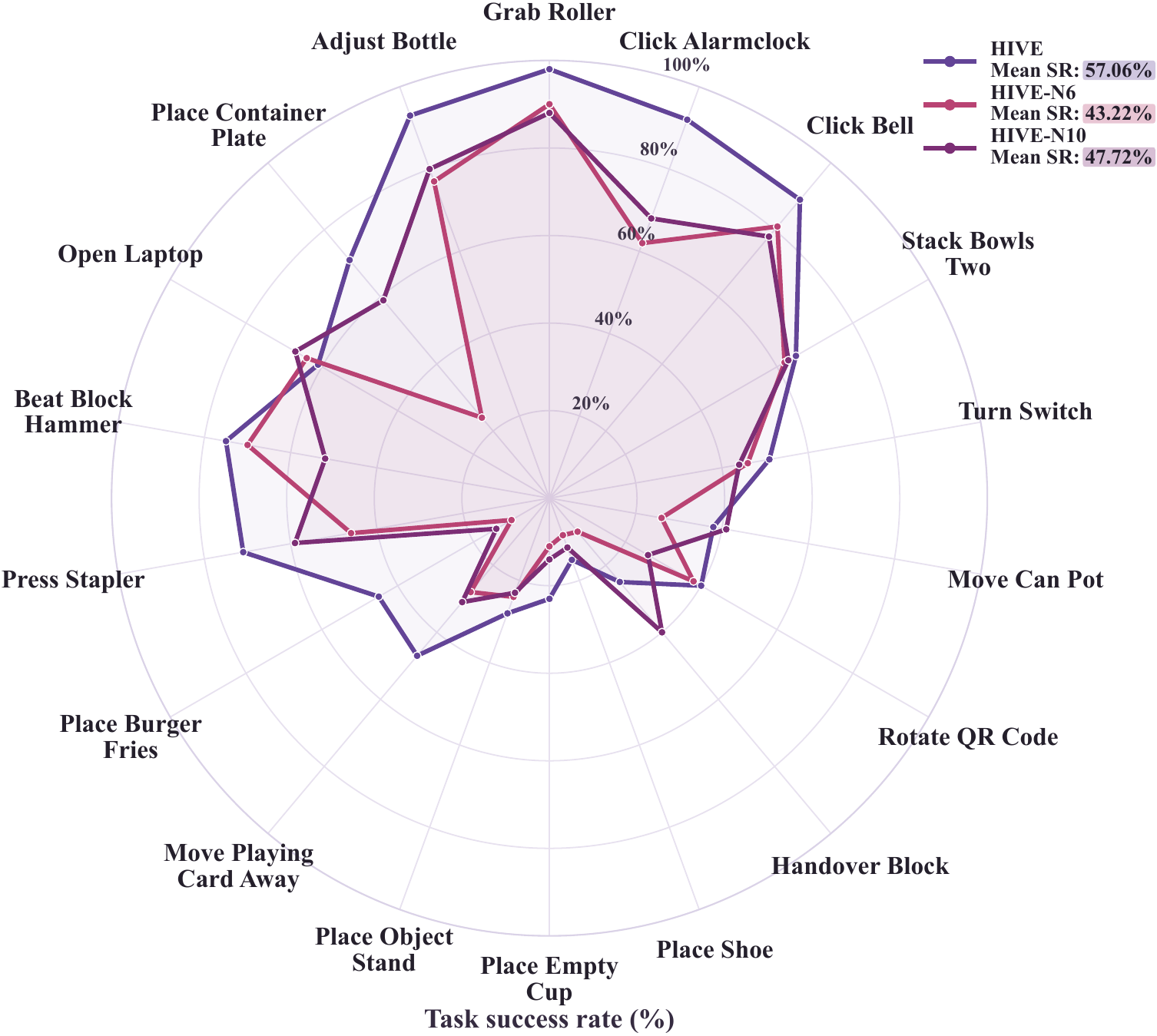}
\caption{History versus noise initialization across 18 tasks.
HIVE-N6 and HIVE-N10 use Gaussian initialization with six and ten
consistency integration steps, respectively.}
\label{fig:noise_success}
\end{minipage}\hfill
\begin{minipage}[b]{0.57\linewidth}
\centering
\includegraphics[width=\linewidth]{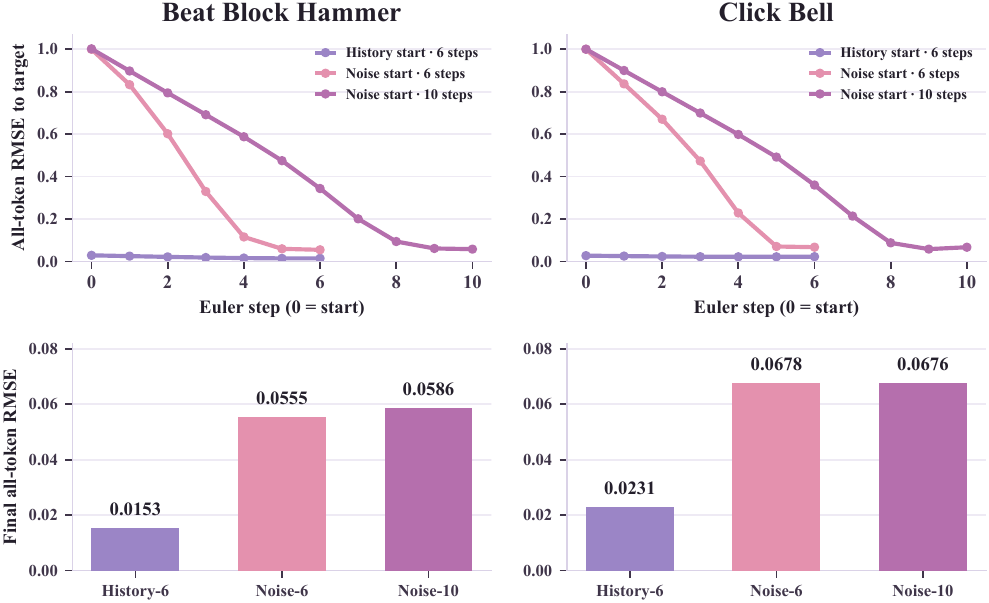}
\caption{OOD flow analysis on Beat Block Hammer and Click Bell. For each task,
the upper panel shows all-token RMSE to the
future target at each Euler step,
The lower panel shows terminal RMSE. History-6 denotes HIVE; Noise-6 and Noise-10 denote
HIVE-N6 and HIVE-N10.}
\label{fig:flow_distance}
\end{minipage}
\end{figure}

\textbf{HIVE-N6/N10} initialize from Gaussian noise and use historical
actions and visual tokens as conditions through causal cross-attention.
Their consistency objectives integrate six/ten steps during training;
HIVE uses six here. At the same six-step budget, HIVE reaches 57.06\%
mean success versus 43.22\% for HIVE-N6, a 13.84-point gain
(Fig.~\ref{fig:noise_success}). Increasing the noise baseline to ten
steps raises success to 47.72\%, still 9.34 points below six-step HIVE.
HIVE also lowers mean full-inference latency from 73.57 to 32.16\,ms
per eight-action chunk, including DINOv3
(Appendix~\ref{sec:runtime_efficiency}). Thus, history initialization
achieves better control with fewer steps and lower latency than HIVE-N10.

For OOD inputs, we track all-token RMSE
$d_k=\|\operatorname{vec}(Z_{\tau_k}-Z_F)\|_2/\sqrt{D}$, where $D$
counts scalar latent entries and $\tau_k=k/N$ for $N$ Euler steps.
Figure~\ref{fig:flow_distance} shows two representative Franka tasks,
averaged over input sequences. History starts closer to the target and
ends with lower error: HIVE reaches 0.0153/0.0231 on the two tasks, versus 0.0555/0.0678 for HIVE-N6 and 0.0586/0.0676 for HIVE-N10.
Observed interactions thus provide a more informative source for future transport.

\subsection{Why Do We Need the Action-Centric Visual Bottleneck?}
\label{sec:acvb_experiment}

\begin{figure}[htbp]
\centering
\includegraphics[width=0.98\linewidth]{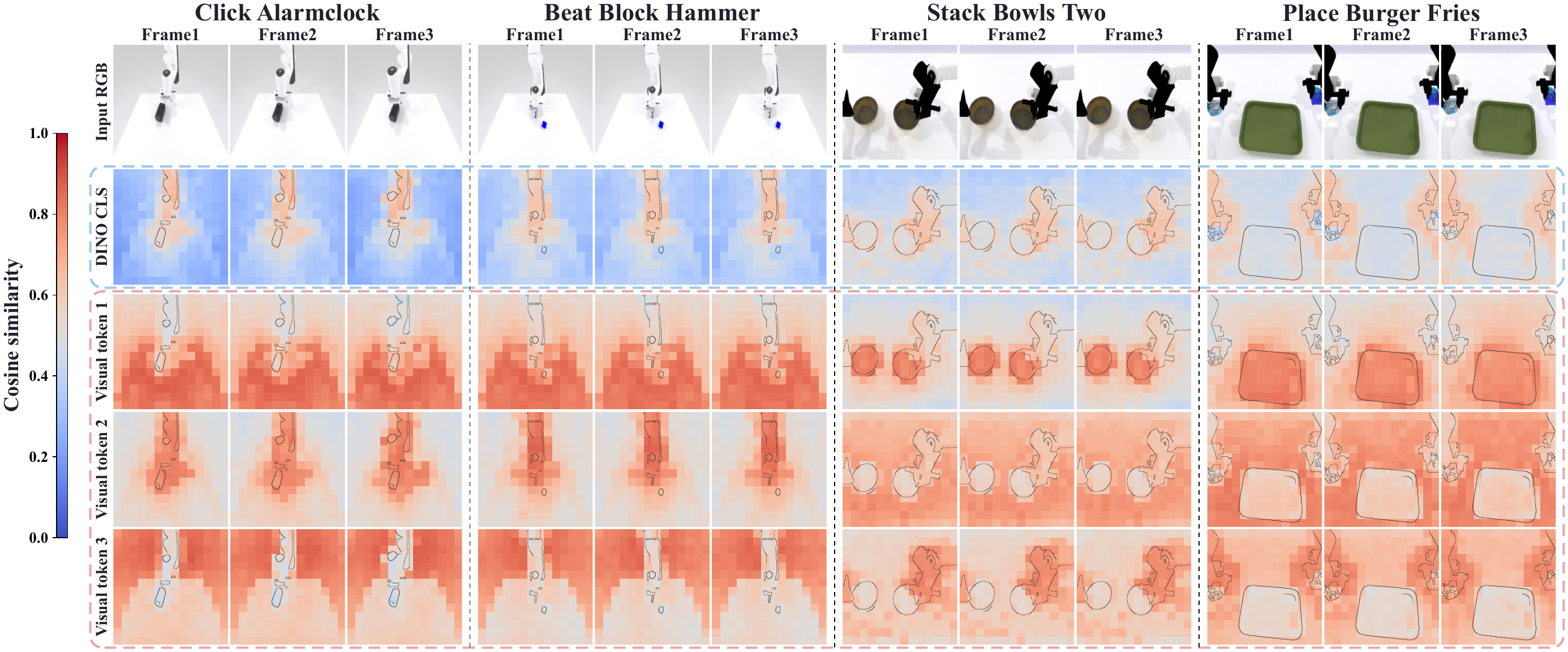}
\caption{Cosine similarity to DINOv3 patch features on OOD images from four
tasks. Each task shows history frames 6--8. Blue outlines mark CLS maps;
pink outlines group the three learned ACVB-token maps. The tokens exhibit
complementary correspondence with objects, robot parts, and background
across adjacent observations.}
\label{fig:token_similarity}
\end{figure}

Figure~\ref{fig:token_similarity} compares CLS and ACVB tokens against
196 DINOv3 patches using cosine similarity on OOD images from two Franka
and two ARX-X5 tasks. It shows the final three history frames. The maps reveal spatial feature correspondences. The frozen
CLS maps (blue) are weaker or more diffuse over manipulation-relevant
regions; ACVB tokens (pink) exhibit complementary correspondence with
objects, robot parts, and background without fixed semantic assignments.
ACVB uses three tokens per frame, about $65\times$ fewer than the dense
patch grid, with 28.5M trainable parameters.

Replacing A2A's trainable ResNet18 with frozen CLS features, projected to
the same 512 dimensions, lowers mean success from 35.33\% to 24.00\%
(Fig.~\ref{fig:a2a_cls}). This comparison changes both the backbone and
its adaptability. Within the same HIVE framework, ACVB improves mean
success from HIVE-CLS's 39.17\% to 57.06\%
(Table~\ref{tab:main_results}), supporting compact, task-adaptive spatial features.

\paragraph{Linear action probes.}
We fit separate ridge probes per task using frozen visual features:
CLS, the mean of three ACVB tokens (ACVB-Mean), or their concatenation
(ACVB-Concat). Each predicts either one action from one frame or eight
future actions from eight history frames. Table~\ref{tab:visual_probe}
reports training-set fits, macro-averaged over 18 task--robot combinations
(protocol and task coverage in Appendix~\ref{sec:probe_protocol}).
At equal feature dimension, ACVB-Mean lowers MSE relative to CLS by
7.56\% and 8.03\% in the two settings. ACVB-Concat improves all three
metrics further, but triples probe input dimensionality. These results
support greater linear action decodability of the task-adapted features.

\begin{table}[htbp]
\centering
\caption{Visual ridge probes: training-set fits averaged over 18 task--robot combinations.
Bold/underline mark best/second-best results. CLS and ACVB-Mean have equal dimensions.}
\label{tab:visual_probe}
\small
\setlength{\tabcolsep}{3pt}
\begin{tabular}{lccc@{\hspace{16pt}}lccc}
\toprule
\multicolumn{4}{c}{Single frame $\rightarrow$ single action} &
\multicolumn{4}{c}{Eight history frames $\rightarrow$ eight future actions} \\
\cmidrule(lr){1-4}\cmidrule(lr){5-8}
Feature & MSE $\downarrow$ & MAE $\downarrow$ & $R^2$ $\uparrow$ &
Feature & MSE $\downarrow$ & MAE $\downarrow$ & $R^2$ $\uparrow$ \\
\midrule
CLS & 0.05832 & 0.13071 & 0.79918 & CLS & 0.06193 & 0.13479 & 0.79949 \\
ACVB-Mean & \underline{0.05392} & \underline{0.12545} & \underline{0.81705} & ACVB-Mean & \underline{0.05696} & \underline{0.12797} & \underline{0.82308} \\
ACVB-Concat & \textbf{0.05117} & \textbf{0.12132} & \textbf{0.82442} &
ACVB-Concat & \textbf{0.05361} & \textbf{0.12336} & \textbf{0.83163} \\
\bottomrule
\end{tabular}
\end{table}

\subsection{Does Causal Temporal Interaction Matter?}
\label{sec:causal}

\begin{figure}[!ht]
\centering
\begin{minipage}[b]{0.485\linewidth}
\centering
\includegraphics[width=1\linewidth]{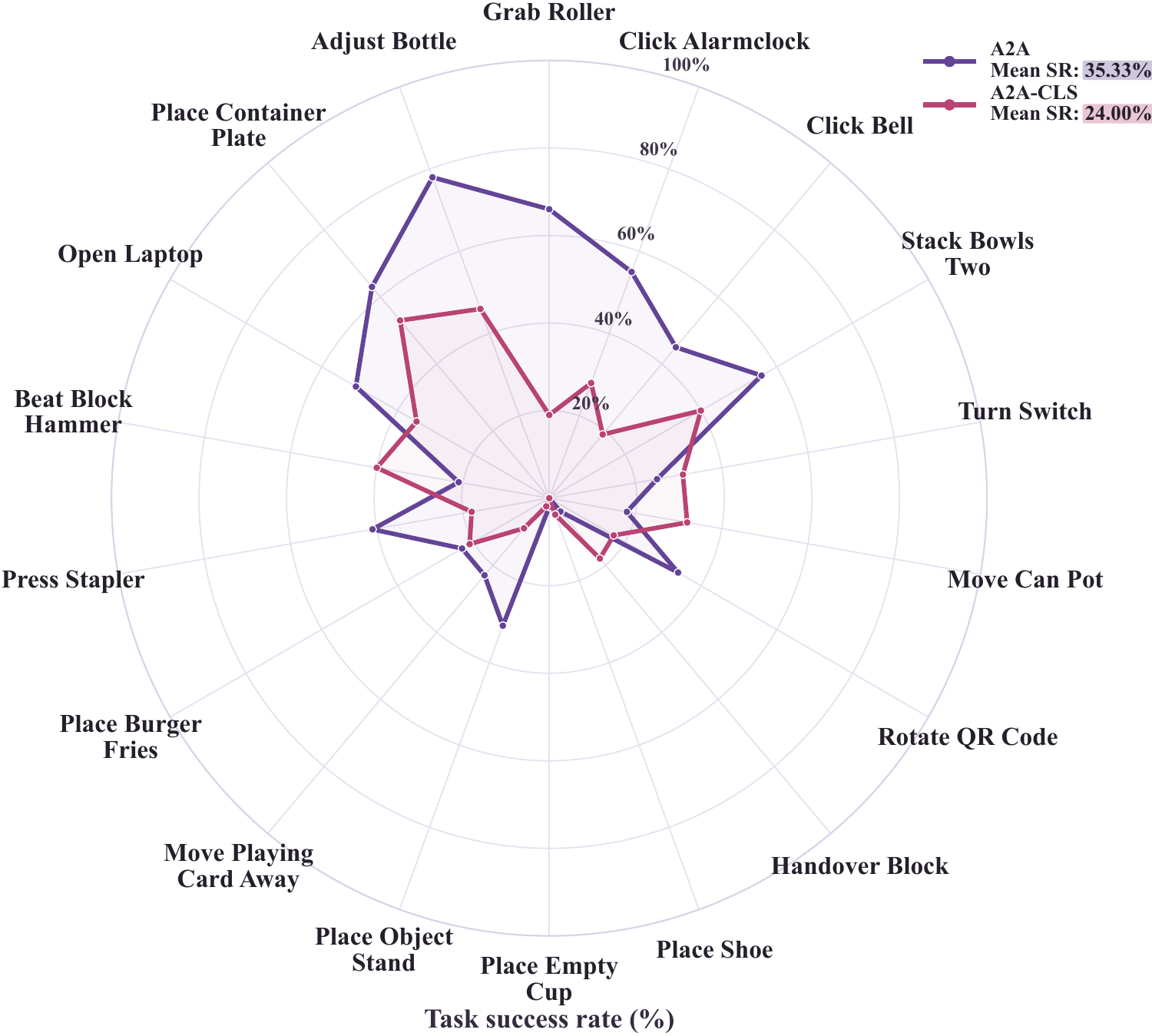}
\caption{A2A versus A2A-CLS across all 18 RoboTwin tasks. Both provide a
512-dimensional visual representation to the policy.}
\label{fig:a2a_cls}
\end{minipage}\hfill
\begin{minipage}[b]{0.485\linewidth}
\centering
\includegraphics[width=1\linewidth]{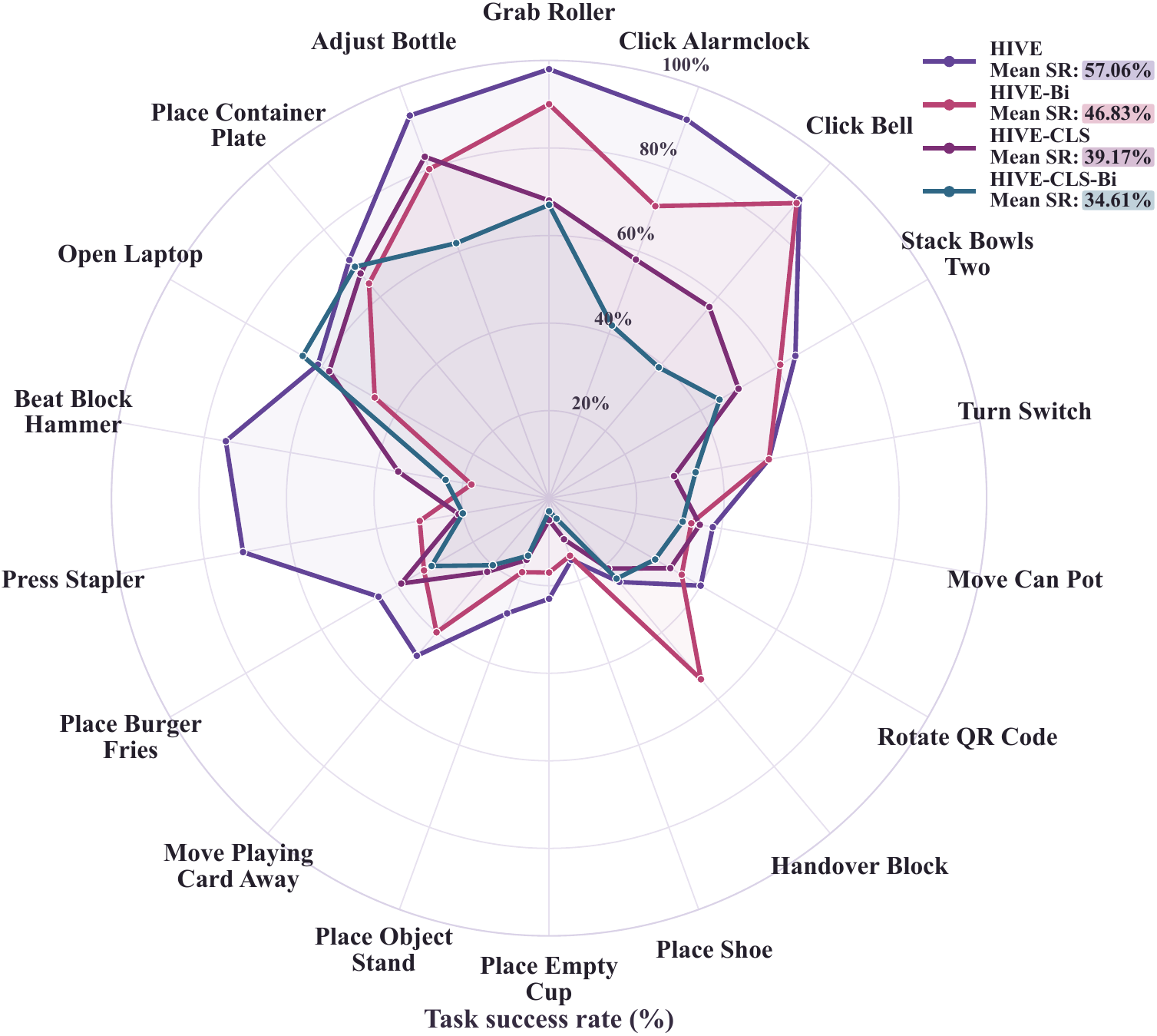}
\caption{Causal versus bidirectional attention on 18 tasks.
HIVE-Bi and HIVE-CLS-Bi use full bidirectional attention.}
\label{fig:causal}
\end{minipage}
\end{figure}

\textbf{HIVE-Bi} and \textbf{HIVE-CLS-Bi} replace the causal mask with
full bidirectional attention while retaining other settings.
Mean success falls from 57.06\% to 46.83\% for HIVE and from 39.17\%
to 34.61\% for HIVE-CLS (Fig.~\ref{fig:causal}). The consistent gains
support preserving temporal action--outcome ordering in joint generation,
with benefits extending across both visual representation choices.

\subsection{Real-World Experiments}
\label{sec:real_world}

\begin{figure}[!ht]
\centering
\includegraphics[width=0.82\linewidth]{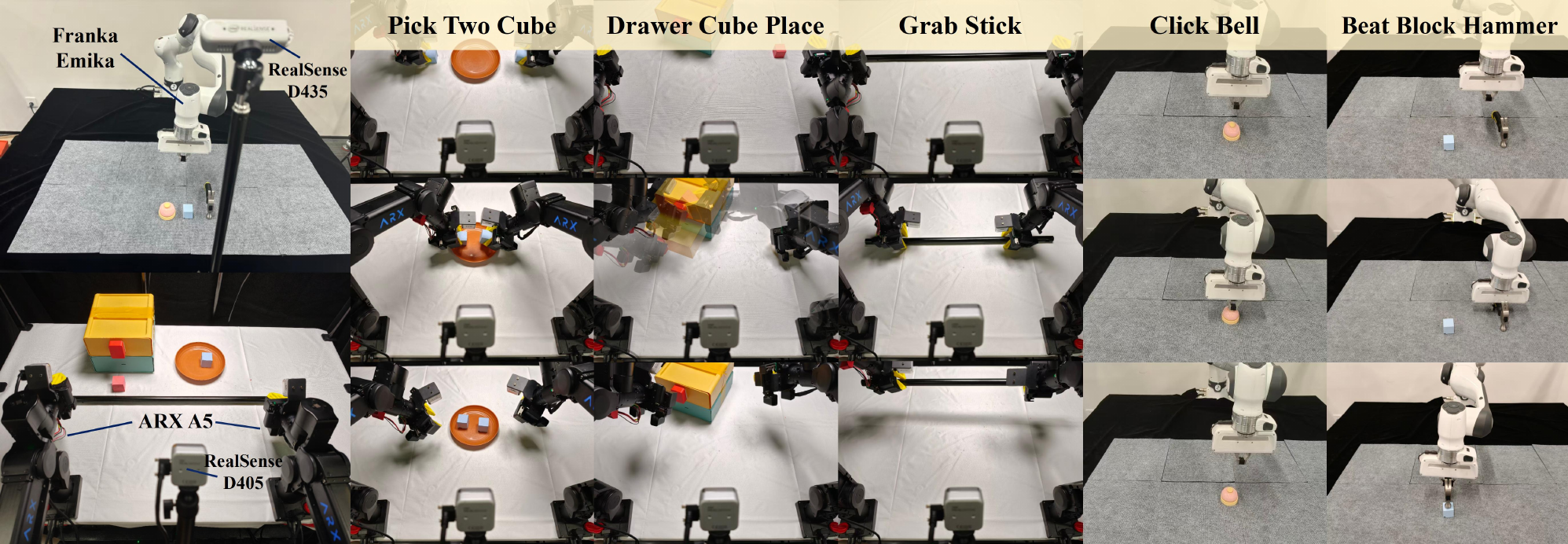}
\caption{Real-world setups and tasks. Left: Franka with a third-person
camera and dual-arm ARX A5 with an egocentric camera. Right: demonstrations
of the three bimanual tasks and two single-arm tasks used for evaluation.}
\label{fig:real_tasks}
\end{figure}

We evaluate three egocentric dual-arm ARX A5 tasks (Pick Two Cube,
Drawer Cube Place, Grab Stick) and two third-person Franka tasks
(Click Bell, Beat Block Hammer), shown in Fig.~\ref{fig:real_tasks}.
Object placements vary across trials; Appendix~\ref{sec:real_initialization}
shows example configurations. HIVE ranks first on all five tasks and
averages 71\% success, compared with 57\% for noise-initialized HIVE-N,
49\% for \hivenovs{}, 44\% for HIVE-CLS, and 32\% for A2A
(Table~\ref{tab:real_world}). These results extend the simulation findings
to physical manipulation across both robot--camera configurations.

\begin{table}[!ht]
\centering
\caption{Real-world success rates (\%). The first three tasks use ARX A5;
the last two use Franka. Each task is evaluated over 20 trials.
Bold indicates the best result in each column.}
\label{tab:real_world}
\small
\renewcommand{\arraystretch}{0.92}
\setlength{\tabcolsep}{4pt}
\begin{tabular}{lcccccc}
\toprule
& \multicolumn{3}{c}{ARX A5 (egocentric)}
& \multicolumn{2}{c}{Franka (third-person)} & \\
\cmidrule(lr){2-4}\cmidrule(lr){5-6}
Method & \shortstack{Pick Two\\Cube} & \shortstack{Drawer\\Cube Place}
& \shortstack{Grab\\Stick} & \shortstack{Click\\Bell}
& \shortstack{Beat Block\\Hammer} & Mean \\
\midrule
A2A & 15 & 25 & 40 & 50 & 30 & 32 \\
HIVE-CLS & 30 & 50 & 45 & 60 & 35 & 44 \\
\hivenovs & 40 & 45 & 50 & 65 & 45 & 49 \\
HIVE-N & 50 & 55 & 60 & 70 & 50 & 57 \\
\textbf{HIVE} & \textbf{65} & \textbf{70} & \textbf{75}
& \textbf{80} & \textbf{65} & \textbf{71} \\
\bottomrule
\end{tabular}
\end{table}
\FloatBarrier
\section{Conclusion and Future Work}

HIVE initializes joint visual--action flow matching from interaction
history, combining compact ACVB tokens with causal temporal attention.
It achieves 57.06\% mean success on 18 RoboTwin tasks and 71\% on five
real-world tasks, outperforming noise initialization with fewer steps
and lower latency. Future work will explore more advanced flow-matching
backbones, incorporate language conditioning, and scale pretraining to
build an efficient and capable robot foundation model.
These extensions aim to improve generalization across tasks and embodiments, support language-guided manipulation, and transfer the benefits of history initialization to broader robotic interaction settings.

\section{Acknowledgments}
\label{sec:acknowledgments}

We gratefully acknowledge GPUFree (\url{https://www.gpufree.cn}) for
providing GPU computing resources that supported this research. The
platform's fast computation, well-configured development environment,
and high operational stability enabled efficient experimentation and
reliable execution of our training and evaluation workloads. We thank
GPUFree for its valuable support throughout this work.

\bibliographystyle{iclr2027_conference}
\bibliography{main}
\clearpage

\clearpage
\appendix
\section*{Appendix}
\addcontentsline{toc}{section}{Appendix}
\section{HIVE-CLS: Global Visual Representation Variant}
\label{sec:HIVE_cls}

\begin{figure}[htbp]
\centering
\includegraphics[width=\linewidth]{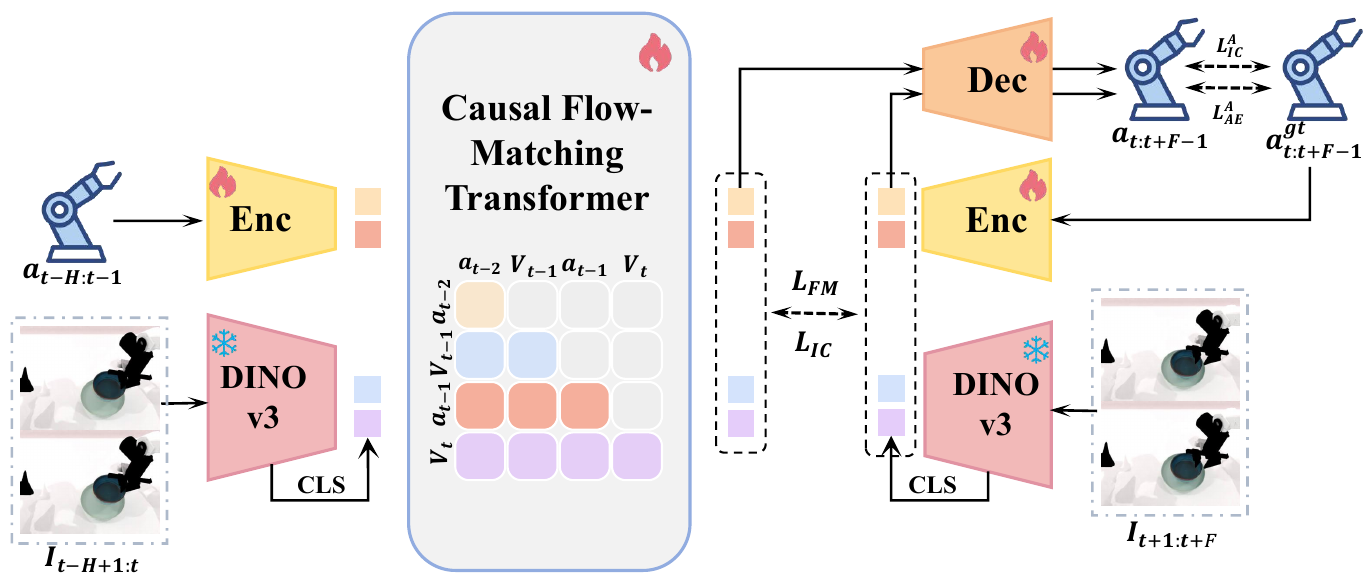}
\caption{HIVE-CLS architecture, illustrated with $H=F=2$. Frozen DINOv3
CLS tokens are interleaved with action embeddings and transported from
history to future by causal flow matching. The supervision branch supplies
future CLS targets for $I_{t+1:t+F}$, together with future actions.}
\label{fig:overview_cls}
\end{figure}

HIVE-CLS is a controlled variant of HIVE that replaces the learned ACVB
token block with a single frozen DINOv3 CLS token per observation. It
retains history initialization, causal temporal attention, and the action
encoder and decoder described in Sec.~\ref{sec:method}.
Figure~\ref{fig:overview_cls} illustrates this variant.

For each image $I_i$, the visual representation is
\begin{equation}
c_i=E_{\mathrm{DINO}}^{CLS}(I_i)\in\mathbb{R}^{768}.
\end{equation}
The historical and future latent sequences become
\begin{equation}
X^H=[z^a_{t-H},c_{t-H+1},\ldots,z^a_{t-1},c_t],\qquad
X^F=[z^a_t,c_{t+1},\ldots,z^a_{t+F-1},c_{t+F}].
\end{equation}
They contain $2H$ and $2F$ tokens, respectively, with $H=F$.
Each action token precedes the observation resulting from its execution.
The causal mask lets each token attend to itself and preceding positions:
$c_{i+1}$ can attend to $z_i^a$, while $z_i^a$ cannot attend to $c_{i+1}$.
The terminal flow state contains predicted action and CLS tokens, and
$D_a$ decodes the action tokens as in HIVE.

The frozen visual targets and visual inference consistency loss are
\begin{equation}
Z_V^{gt}=E_{\mathrm{DINO}}^{CLS}(I_{t+1:t+F}),\qquad
\mathcal{L}_{IC}^{V}=\left|\hat{Z}_F^V-Z_V^{gt}\right|_1.
\end{equation}
Since this variant uses frozen CLS features without ACVB, it omits both
prediction-side dense-feature alignment and target-side visual
reconstruction. The action objectives are unchanged, and its total loss is
\begin{equation}
\mathcal{L}_{CLS}
=\lambda_{FM}(\mathcal{L}_{FM}^{A}+\mathcal{L}_{FM}^{V})
+\lambda_{AE}^{A}\mathcal{L}_{AE}^{A}
+\lambda_{IC}(\mathcal{L}_{IC}^{A}+\mathcal{L}_{IC}^{V}).
\end{equation}
The visual flow-matching term uses the frozen CLS targets. Comparisons
with HIVE in Sec.~\ref{sec:acvb_experiment} assess the effect of replacing
compact, trainable spatial features with this global representation.

\section{Detailed Results for Additional Policies}
\label{sec:additional_results}

Table~\ref{tab:additional_policies} complements Table~\ref{tab:main_results}
with the policies used in the radar comparisons but not listed in the
main table. All entries are success rates in percent. Means are unweighted
averages over the indicated tasks. The suffixes -VS and -Bi denote removal
of visual supervision and use of bidirectional attention, respectively;
HIVE-N6/N10 use Gaussian initialization with six/ten consistency steps.

\begin{table}[!ht]
\centering
\caption{Per-task success rates (\%) for additional policies on RoboTwin.
Franka and ARX-X5 means use 12 and 6 tasks, respectively; the overall mean
uses all 18 tasks.}
\label{tab:additional_policies}
\small
\setlength{\tabcolsep}{3pt}
\renewcommand{\arraystretch}{1.0}
\resizebox{0.95\linewidth}{!}{%
\begin{tabular}{l*{7}{c}}
\toprule
Task & \shortstack{HIVE-\\N6} & \shortstack{HIVE-\\N10}
& \shortstack{HIVE-\\VS} & \shortstack{HIVE-\\Bi} & \shortstack{A2A-\\CLS}
& \shortstack{HIVE-CLS\\-VS} & \shortstack{HIVE-CLS\\-Bi} \\
\midrule
\multicolumn{8}{l}{\textit{Franka (third-person)}} \\
Adjust Bottle & 77 & 80 & 65 & 80 & 46 & 39 & 62 \\
Beat Block Hammer & 70 & 52 & 68 & 18 & 40 & 18 & 24 \\
Click Alarmclock & 62 & 68 & 89 & 71 & 28 & 22 & 42 \\
Click Bell & 81 & 78 & 74 & 88 & 19 & 51 & 39 \\
Open Laptop & 64 & 67 & 54 & 46 & 35 & 58 & 65 \\
Place Shoe & 9 & 12 & 17 & 14 & 4 & 8 & 5 \\
Place Empty Cup & 11 & 14 & 13 & 17 & 0 & 5 & 3 \\
Move Playing Card Away & 28 & 31 & 22 & 40 & 9 & 9 & 20 \\
Press Stapler & 46 & 59 & 29 & 30 & 18 & 16 & 20 \\
Turn Switch & 46 & 44 & 46 & 51 & 31 & 33 & 34 \\
Rotate QR Code & 38 & 26 & 15 & 35 & 17 & 19 & 28 \\
Place Object Stand & 24 & 23 & 11 & 18 & 2 & 14 & 14 \\
\midrule
Franka mean & 46.33 & 46.17 & 41.92 & 42.33 & 20.75 & 24.33 & 29.67 \\
\midrule
\multicolumn{8}{l}{\textit{ARX-X5 (egocentric)}} \\
Grab Roller & 90 & 88 & 92 & 90 & 19 & 53 & 67 \\
Handover Block & 10 & 40 & 15 & 54 & 18 & 5 & 24 \\
Place Container Plate & 24 & 59 & 53 & 64 & 53 & 67 & 69 \\
Place Burger Fries & 10 & 14 & 45 & 33 & 21 & 38 & 31 \\
Move Can Pot & 26 & 41 & 56 & 33 & 32 & 35 & 31 \\
Stack Bowls Two & 62 & 63 & 46 & 61 & 40 & 30 & 45 \\
\midrule
ARX-X5 mean & 37.00 & 50.83 & 51.17 & 55.83 & 30.50 & 38.00 & 44.50 \\
Overall mean & 43.22 & 47.72 & 45.00 & 46.83 & 24.00 & 28.89 & 34.61 \\
\bottomrule
\end{tabular}%
}
\end{table}
\FloatBarrier

\section{Real-World Initial Object Configurations}
\label{sec:real_initialization}

\begin{figure}[htbp]
\centering
\includegraphics[width=\linewidth]{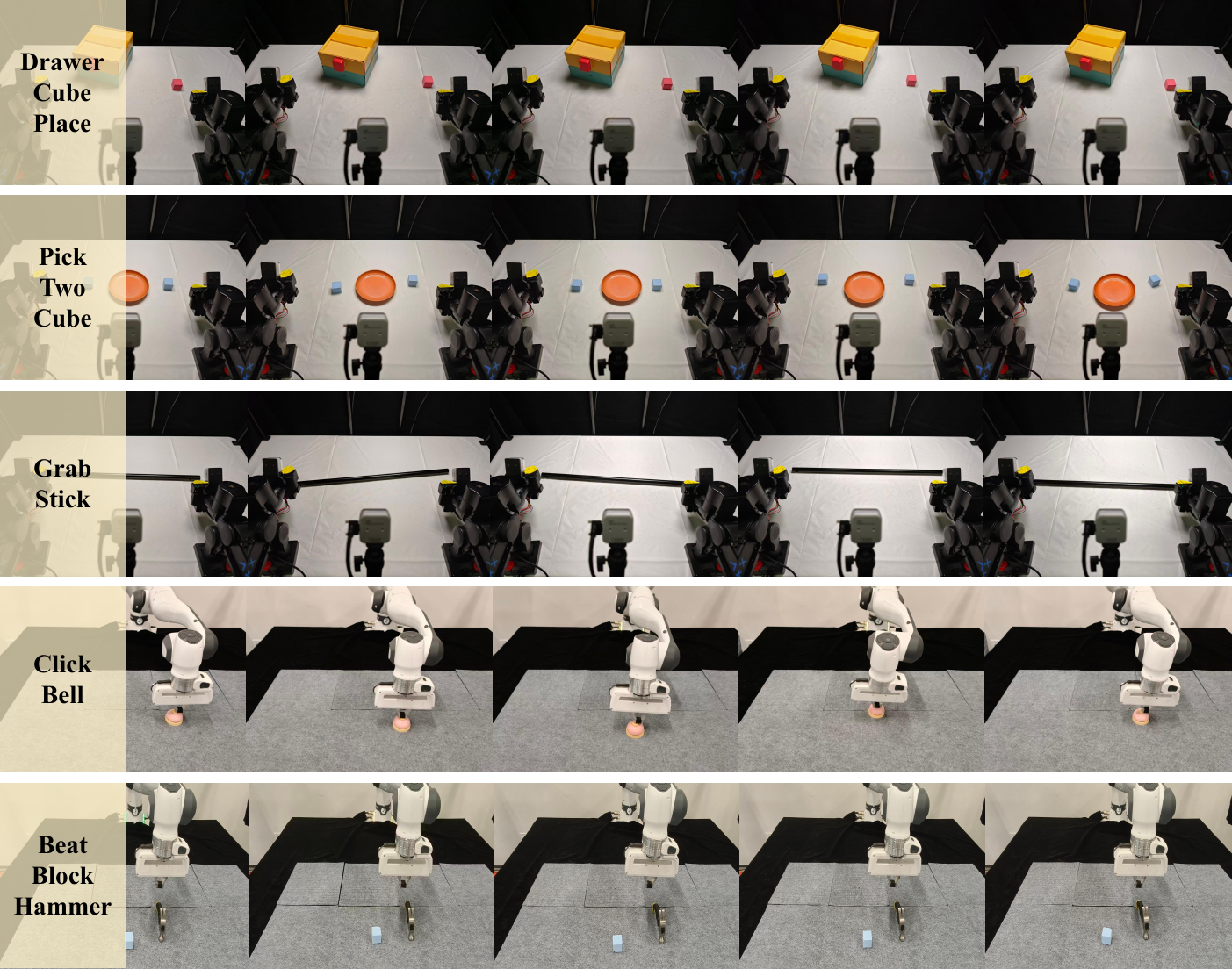}
\caption{Examples of initial object configurations used in real-world
evaluation. Each row shows five sampled arrangements for one task.
From top to bottom: Drawer Cube Place, Pick Two Cube, Grab Stick,
Click Bell, and Beat Block Hammer. The first three tasks use dual-arm
ARX A5; the last two use Franka.}
\label{fig:real_initial_positions}
\end{figure}

The real-world evaluation varies the initial object placements across
trials of each task. Figure~\ref{fig:real_initial_positions} presents five
sampled configurations for each of the five tasks. These examples document
variation in object position and relative arrangement, so the reported
success rates assess robustness across initial spatial configurations.

\section{Model Architectures and Parameter Counts}
\label{sec:model_architectures}

Table~\ref{tab:model_architectures} specifies HIVE, HIVE-small, and
HIVE-CLS for the 14-dimensional bimanual action configuration. All use
$H=F=8$ and a frozen DINOv3 ViT-B/16 backbone with 85,660,416 parameters.
Images are resized to $224\times224$ and normalized. DINOv3 produces
196 patch tokens of dimension 768; its CLS and four register tokens are
excluded from ACVB. HIVE-CLS instead retains only the global CLS token.

\begin{table}[htbp]
\centering
\caption{Architectures of the three HIVE variants. Dimensions and action
heads correspond to the 14-dimensional configuration.}
\label{tab:model_architectures}
\small
\setlength{\tabcolsep}{4pt}
\resizebox{\linewidth}{!}{%
\begin{tabular}{lccc}
\toprule
Component & HIVE & HIVE-small & HIVE-CLS \\
\midrule
Frozen visual backbone & DINOv3 ViT-B/16 & DINOv3 ViT-B/16 & DINOv3 ViT-B/16 \\
ACVB layers / width & 4 / 768 & 3 / 768 & -- \\
ACVB heads / FFN width & 6 / 3072 & 6 / 1536 & -- \\
Visual tokens per frame & 3 & 3 & 1 (CLS) \\
Visual input projection & Identity & $768\to256$ & Identity \\
Action encoder & $14\to768\to768$ & $14\to256\to256$ & $14\to768\to768$ \\
Joint sequence shape & $32\times768$ & $32\times256$ & $16\times768$ \\
Flow layers / width / heads & 6 / 768 / 6 & 6 / 256 / 4 & 6 / 768 / 6 \\
Flow FFN width & 3072 & 1024 & 3072 \\
Action decoder & $768\to768\to768\to14$ & $256\to256\to256\to14$ & $768\to768\to768\to14$ \\
Visual supervision projection & Identity & $256\to768$ & Identity \\
\bottomrule
\end{tabular}%
}
\end{table}

ACVB processes each frame independently with learned patch-position
embeddings, pre-LayerNorm residual attention/FFN blocks, GELU, and dropout
0.1. It selects the final three patch positions and applies LayerNorm;
there are no additional query tokens or temporal attention within ACVB.
HIVE-small projects these 768-dimensional features into its 256-dimensional
flow space and maps predicted visual features back to 768 dimensions for
feature supervision. The flow blocks use per-head query/key normalization,
RoPE, and six-way time modulation. A 256-dimensional sinusoidal time
embedding is mapped through a 1024-dimensional Mish MLP to the flow width.

History and future branches share ACVB and the action encoder; action
reconstruction and flow prediction share the decoder. Table~\ref{tab:model_parameters}
counts each shared module once. HIVE-CLS removes ACVB while retaining
HIVE's remaining trainable modules. Frozen backbone parameters are excluded
from the trainable totals but remain part of each deployed model.

\begin{table}[htbp]
\centering
\caption{Exact trainable parameter counts by module. The frozen DINOv3
backbone (85.66M parameters) is excluded.}
\label{tab:model_parameters}
\small
\begin{tabular}{lccc}
\toprule
Module & HIVE & HIVE-small & HIVE-CLS \\
\midrule
ACVB & 28,503,552 & 14,333,184 & 0 \\
Visual input projection & 0 & 196,864 & 0 \\
Action encoder (state MLP) & 602,112 & 69,632 & 602,112 \\
Modality embeddings & 1,536 & 512 & 1,536 \\
Flow Transformer & 66,006,272 & 7,760,128 & 66,006,272 \\
Action decoder & 1,191,950 & 135,182 & 1,191,950 \\
Visual supervision projection & 0 & 197,376 & 0 \\
\midrule
Total & 96,305,422 & 22,692,878 & 67,801,870 \\
\bottomrule
\end{tabular}
\end{table}

\section{Success Rates and Trainable Model Size}
\label{sec:lightweight_results}

Table~\ref{tab:parameter_success} compares trainable model size and task
success, with separate columns for the same 12-task Franka and six-task
ARX-X5 subsets. HIVE-small reduces trainable parameters from 96.31M to
22.69M, a 76.44\% reduction, while retaining 52.11\% mean success versus
57.06\% for HIVE. The decrease is 6.50 percentage points on Franka and
1.83 points on ARX-X5. On ARX-X5, it improves Handover Block and ties Place
Container Plate; the largest decrease is on Place Burger Fries
(30\% versus 45\%). Thus, the close bimanual average does not imply
uniform performance across tasks.

\begin{table}[htbp]
\centering
\caption{Trainable parameters and mean success rates (\%). M denotes
millions of parameters; frozen backbone parameters are excluded for HIVE
variants. -- indicates unavailable data. Success rates are compared within
each task subset.}
\label{tab:parameter_success}
\small
\begin{tabular}{lcccc}
\toprule
Method & \shortstack{Trainable\\parameters (M)} & \shortstack{Franka\\12 tasks}
& \shortstack{ARX-X5\\6 tasks} & \shortstack{Overall\\18 tasks} \\
\midrule
DP & 96.89 & 13.33 & 3.00 & 9.89 \\
VITA & 31.86 & 25.58 & 35.33 & 28.83 \\
Patch Policy & 32.33 & 25.67 & 43.33 & 31.56 \\
A2A & 34.75 & 33.83 & 38.33 & 35.33 \\
HIVE-CLS & 67.80 & 35.42 & 46.67 & 39.17 \\
HIVE & 96.31 & 57.08 & 57.00 & 57.06 \\
\textbf{HIVE-small} & \textbf{22.69} & \textbf{50.58} & \textbf{55.17} & \textbf{52.11} \\
\bottomrule
\end{tabular}
\end{table}

\noindent\textit{Parameter accounting.} HIVE counts refer to the
14-dimensional configuration in Table~\ref{tab:model_parameters}.
Baseline counts are reported implementation values. A2A's 34.75M
includes its trainable 11.18M-parameter ResNet18 visual encoder.

HIVE-small uses fewer trainable parameters and exceeds the reported Franka
success rates of DP, VITA, Patch Policy, A2A, and HIVE-CLS.
Compared with HIVE-CLS, it uses
fewer trainable parameters and achieves higher success on both robot
configurations. These results support a favorable parameter--success
trade-off.

\begin{table}[htbp]
\centering
\caption{Per-task success rates (\%) for HIVE and HIVE-small.
Means are unweighted over the indicated tasks.}
\label{tab:small_task_results}
\small
\setlength{\tabcolsep}{10pt}
\begin{tabular}{lcc}
\toprule
Task & HIVE & HIVE-small \\
\midrule
\multicolumn{3}{l}{\textit{Franka (third-person)}} \\
Adjust Bottle & 93 & 75 \\
Beat Block Hammer & 75 & 67 \\
Click Alarmclock & 92 & 85 \\
Click Bell & 89 & 85 \\
Open Laptop & 61 & 72 \\
Place Shoe & 15 & 13 \\
Place Empty Cup & 23 & 18 \\
Move Playing Card Away & 47 & 18 \\
Press Stapler & 71 & 65 \\
Turn Switch & 51 & 51 \\
Rotate QR Code & 40 & 30 \\
Place Object Stand & 28 & 28 \\
\midrule
Franka mean & 57.08 & 50.58 \\
\midrule
\multicolumn{3}{l}{\textit{ARX-X5 (egocentric)}} \\
Grab Roller & 98 & 96 \\
Handover Block & 25 & 35 \\
Place Container Plate & 71 & 71 \\
Place Burger Fries & 45 & 30 \\
Move Can Pot & 38 & 36 \\
Stack Bowls Two & 65 & 63 \\
\midrule
ARX-X5 mean & 57.00 & 55.17 \\
\midrule
Overall mean & 57.06 & 52.11 \\
\bottomrule
\end{tabular}
\end{table}
\FloatBarrier

\subsection{Inference Latency and GPU Memory}
\label{sec:runtime_efficiency}

Table~\ref{tab:hive_runtime} reports the supplementary median timings
for HIVE-small and HIVE under FP32, batch size one, eight input frames,
eight output actions, and six flow integration steps. Latency is per
eight-action chunk. Full inference includes DINOv3 but excludes camera
acquisition, environment rendering, and robot execution. Components are
timed independently and need not sum to the full-inference time.

\begin{table}[htbp]
\centering
\caption{HIVE-small versus HIVE. Latencies are supplementary-run medians
(ms per eight-action chunk); peak allocated GPU memory (MiB) comes from
the original profiling run. Lower is better.}
\label{tab:hive_runtime}
\small
\setlength{\tabcolsep}{6pt}
\begin{tabular}{lccc}
\toprule
Metric & HIVE-small & HIVE & Reduction \\
\midrule
Full inference, including DINOv3 & 30.44 & 31.66 & 3.8\% \\
Visual compressor & 1.81 & 3.23 & 43.8\% \\
Flow integration, ordinary calls & 22.80 & 23.46 & 2.8\% \\
Flow integration, CUDA Graph replay & 2.84 & 5.45 & 47.9\% \\
\midrule
Peak allocated memory, including DINOv3 & 495.05 & 775.90 & 36.2\% \\
\bottomrule
\end{tabular}
\end{table}

HIVE-small substantially reduces compressor latency and peak memory,
while its full-inference latency is only modestly lower. CUDA Graph replay
is an integration diagnostic, not end-to-end deployment latency; its
larger reduction indicates that execution overhead affects the realized
speed benefit. The table retains peak allocated memory rather than
mixing it with reserved memory or device-wide occupancy. HIVE-N10 uses
ten steps and lacks a matching supplementary median measurement, so it
is excluded from this six-step comparison.

\paragraph{History versus noise initialization.}
In the original profiling run, HIVE (six steps) and HIVE-N10 (ten steps)
require 32.16 and 73.57\,ms mean full-inference latency per eight-action
chunk, respectively, including DINOv3. This is a 56.3\% latency reduction
with 40\% fewer integration steps. These measurements use FP32, batch
size one, and eight input frames; they exclude camera acquisition,
environment rendering, and robot execution. Both numbers are means from
the same run, distinct from the supplementary medians in
Table~\ref{tab:hive_runtime}. The comparison measures the complete
policies, including their different history-conditioning mechanisms.

\section{Detailed Training Objectives}
\label{sec:objective_details}

This section expands the objective in Eq.~\ref{eq:hive_objective}.
We set $\lambda_{AE}^{V}=\lambda_{align}=0.1$ and
$\lambda_{FM}=\lambda_{AE}^{A}=\lambda_{IC}=1.0$ in all experiments.
All losses are averaged over training examples. We write
$A^{gt}=A_{t:t+F-1}^{gt}$ and obtain $\hat{Z}_F$ by integrating the
learned flow from $Z_H$ over $\tau\in[0,1]$. Superscripts $A$ and $V$
select the action and visual positions of this terminal sequence.

\paragraph{Action reconstruction.}
The same action encoder processes historical and future actions, and
the shared decoder reconstructs encoded actions and decodes predictions:
\begin{equation}
\mathcal{L}_{AE}^{A}
=\left\|D_a(E_a(A^{gt}))-A^{gt}\right\|_1.
\label{eq:action_reconstruction}
\end{equation}

\paragraph{Visual feature alignment and target reconstruction.}
For compact tokens $U=[u_1,\ldots,u_M]$ and frozen dense patch features
$P_j^{gt}=[p_{j,1}^{gt},\ldots,p_{j,P}^{gt}]$, define
\begin{equation}
\ell_{align}(U,P_j^{gt})=
\frac{1}{P}\sum_{p=1}^{P}\left(1-
\max_{1\leq r\leq M}
\frac{u_r^\top p_{j,p}^{gt}}
{\|u_r\|_2\|p_{j,p}^{gt}\|_2}\right).
\label{eq:dense_compact_alignment}
\end{equation}
Each patch is matched to its most similar compact token, encouraging
the token set to cover dense visual features without prescribed regions.
Let $Z_j^\star=E_{\mathrm{ACVB}}(P_j^{gt})$ and collect the future
visual target as $Z_V^\star=[Z_{t+1}^\star,\ldots,Z_{t+F}^\star]$.
These blocks form the visual positions of $Z_F$, interleaved with
actions at $t,\ldots,t+F-1$. The prediction-side and target-side losses are
\begin{equation}
\mathcal{L}_{align}=\frac{1}{F}\sum_{j=t+1}^{t+F}
\ell_{align}(\hat{Z}_j^V,P_j^{gt}),\qquad
\mathcal{L}_{AE}^{V}=\frac{1}{F}\sum_{j=t+1}^{t+F}
\ell_{align}(Z_j^\star,P_j^{gt}).
\label{eq:visual_alignment_losses}
\end{equation}
Here $\hat{Z}_j^V$ is the predicted block in $\hat{Z}_F$ for observation
$I_j$. The second term directly supervises the three target-side ACVB
tokens against all 196 source patches. Gradients update the shared ACVB
while DINOv3 remains frozen. This reconstruction-style feature constraint
reduces information loss without a patch decoder or pixel reconstruction.

\paragraph{Inference consistency.}
Following A2A~\citep{jia2026action}, the action endpoint is supervised
in both latent and original action spaces, with $\lambda_A>0$:
\begin{equation}
\mathcal{L}_{IC}^{A}
=\left\|\hat{Z}_F^A-E_a(A^{gt})\right\|_1
+\lambda_A\left\|D_a(\hat{Z}_F^A)-A^{gt}\right\|_1,\qquad
\mathcal{L}_{IC}^{V}=\left\|\hat{Z}_F^V-Z_V^\star\right\|_1.
\label{eq:inference_consistency_details}
\end{equation}
The action term connects ODE-generated latents to executable actions;
the visual term aligns the integrated prediction with compact future
targets. These endpoint losses complement velocity supervision along
the interpolated flow path.

\section{ACVB Token-Count Ablation}
\label{sec:token_ablation}

\begin{figure}[htbp]
\centering
\includegraphics[width=0.94\linewidth]{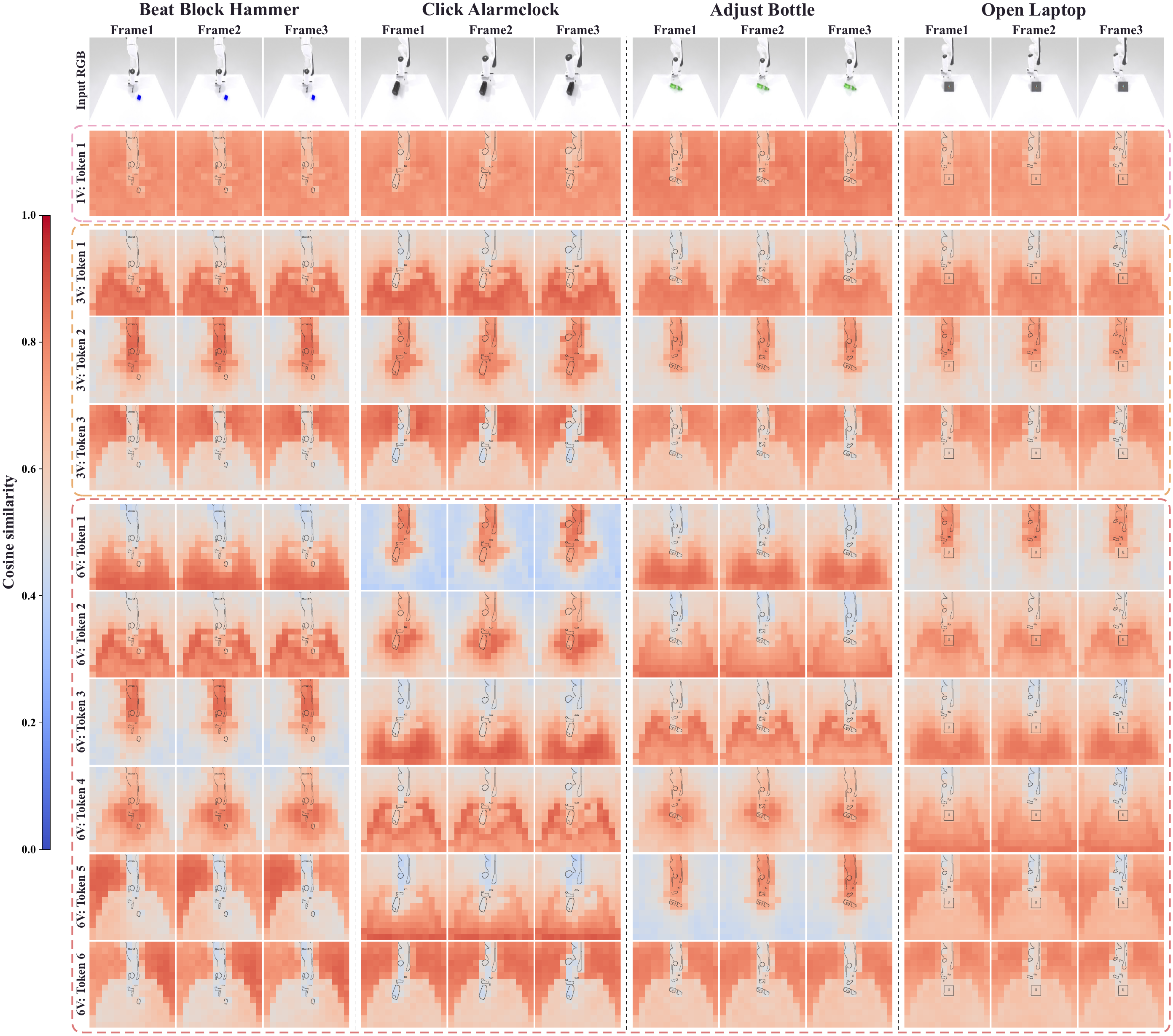}
\caption{ACVB token-count ablation on four Franka tasks. Cosine
correspondences between compressed tokens and the 196 DINOv3 patch tokens
are shown for one, three, and six tokens. One token spreads attention across
the image, whereas six tokens can be redundant or mix foreground and
background; three tokens separate manipulation-relevant regions most clearly.}
\label{fig:token_count}
\end{figure}

We compare one-, three-, and six-token ACVB variants using the same HIVE
architecture and training procedure. Figure~\ref{fig:token_count} shows
cosine correspondences between compressed tokens and the 196 frozen DINOv3
patch tokens on four Franka tasks. With one token, the representation spreads
over the entire image and does not separate the manipulated object from the
background. Six tokens provide more capacity, but some tokens are redundant,
while others mix the object and background or capture distracting regions.
Three tokens provide the clearest separation of manipulation-relevant
content with the smallest representation that preserves this structure.

Table~\ref{tab:token_count} reports the corresponding 12-task Franka
success rates. HIVE with three tokens has the highest mean success (57.08\%),
compared with 44.17\% for one token and 48.25\% for six tokens. Thus, the
three-token setting is both task-effective and more compact than the
six-token alternative.

\begin{table}[htbp]
\centering
\caption{Franka success rates (\%) for different ACVB token counts.
Means average the 12 third-person tasks.}
\label{tab:token_count}
\small
\setlength{\tabcolsep}{4pt}
\begin{tabular}{lccc}
\toprule
Task & HIVE-1 & HIVE-3 & HIVE-6 \\
\midrule
Adjust Bottle & 83 & \textbf{93} & 82 \\
Beat Block Hammer & 64 & \textbf{75} & 69 \\
Click Alarmclock & 86 & \textbf{92} & 79 \\
Click Bell & 77 & \textbf{89} & 86 \\
Open Laptop & 52 & \textbf{61} & 44 \\
Place Shoe & 8 & \textbf{15} & 9 \\
Place Empty Cup & 5 & \textbf{23} & 17 \\
Move Playing Card Away & 26 & \textbf{47} & 34 \\
Press Stapler & 45 & \textbf{71} & 65 \\
Turn Switch & 47 & \textbf{51} & 42 \\
Rotate QR Code & 22 & \textbf{40} & 26 \\
Place Object Stand & 15 & \textbf{28} & 26 \\
\midrule
Mean & 44.17 & \textbf{57.08} & 48.25 \\
\bottomrule
\end{tabular}
\end{table}

\section{Visual Linear Probe Protocol}
\label{sec:probe_protocol}

\paragraph{Data and interpretation.}
Table~\ref{tab:visual_probe} covers 18 task--robot combinations: 12 Franka
and six ARX-X5 tasks, with 1,150 trajectories and 150,433 raw frames.
Each task has an independent probe fitted on all its valid in-domain
windows and evaluated on those same windows. There is no validation/test
split or OOD evaluation in this table. Metrics are averaged within each
task and then equally over tasks; overlapping windows are not independent
trajectories. The results quantify linear action fitting, not generalization.

Franka uses 50 trajectories per task (600 trajectories, 71,327 frames),
third-person images, and 16-dimensional action labels. Its tasks are
Adjust Bottle, Beat Block Hammer, Click Alarmclock, Click Bell,
Move Playing Card Away, Open Microwave, Place Container Plate,
Place Object Stand, Place Shoe, Press Stapler, Rotate QR Code, and Turn
Switch. Relative to Table~\ref{tab:main_results}, this probe suite replaces
Open Laptop and Place Empty Cup with Open Microwave and Place Container Plate.
ARX-X5 uses head-camera images and 14-dimensional actions on Grab Roller,
Handover Block, Move Can Pot, Place Burger Fries, Place Container Plate,
and Stack Bowls Two. Each has 100 trajectories except Move Can Pot (50),
totaling 550 trajectories and 79,106 frames. Place Container Plate is
counted separately for the two robots, yielding 17 distinct task names.

\paragraph{Features and frozen weights.}
For each task, the largest-numbered available checkpoint in the specified
action-reconstruction checkpoint directory supplies its configured EMA
weights; probe metrics are not used for selection. DINOv3 and the trained
task-specific compressor remain frozen. Images are converted to float32
in $[0,1]$, resized bilinearly to $224\times224$, and normalized with
ImageNet statistics. From the same DINOv3 pass, we extract either the
768-dimensional CLS feature or 196 patch tokens, excluding CLS and four
register tokens. The compressor's last three output positions after
LayerNorm provide the ACVB tokens. No flow network or action decoder is used.

ACVB-Mean averages the three tokens within each frame, retaining 768
dimensions like CLS. ACVB-Concat flattens them in token order to 2,304
dimensions. History features concatenate frames from oldest to newest,
giving input dimensions 6,144 for CLS/Mean and 18,432 for Concat.
Thus, CLS versus Mean controls probe capacity, whereas Concat has three
times as many input weights. The compressor has received task supervision,
unlike the frozen CLS representation; this is not a matched pretraining
budget comparison.

\paragraph{Temporal labels and windows.}
Let $q_t$ denote the raw recorded joint/gripper vector. Consistent with
the policy preprocessing and this paper's timing, the action label is
$a_t=q_{t+1}$. Single-frame probes map $I_t$ to $a_t$, using
$0\leq t\leq T-2$ for an episode of $T$ records. History probes map
$I_{t-7:t}$ to $A_{t:t+7}=[q_{t+1},\ldots,q_{t+8}]$, using
$7\leq t\leq T-9$. There are $T-1$ and $\max(T-15,0)$ valid windows,
respectively, constructed within each episode without boundary padding.
All features within a setting use identical windows. The two settings
have different sample sets and targets, so their raw errors do not isolate
the benefit of history. Eight actions are predicted jointly in one linear
mapping, with no autoregression, future images, robot state, historical
actions, text, time index, or episode identifier as inputs.

\paragraph{Ridge fitting.}
For $N$ samples, input dimension $D$, and output dimension
$K=F_p d_a$ with probe horizon $F_p\in\{1,8\}$, let
$X\in\mathbb{R}^{N\times D}$ and $Y\in\mathbb{R}^{N\times K}$.
Features use training-set means $\mu_j$ and population standard
deviations $s_j$; values of $s_j<10^{-6}$ are replaced by one:
\begin{equation}
Z_{ij}=\frac{X_{ij}-\mu_j}{s_j\sqrt{D}},\qquad
\min_{W,b}\ \frac{1}{N}\|ZW+\mathbf{1}b^\top-Y\|_F^2
+0.01\|W\|_F^2.
\end{equation}
The bias is unregularized. Labels remain in their original units and are
centered only for solving, with their mean restored by the bias. The
regularization strength is fixed for all tasks and settings without
hyperparameter search. A float64 GPU direct solve uses the smaller primal
or dual system with diagonal regularization $0.01N$ and relative residual
below $10^{-8}$. There are no optimizer, learning-rate, or epoch settings.
Feature extraction uses batch size 32. The two reported settings require
108 probes in total (18 tasks, three features, two prediction settings).

\paragraph{Metrics.}
MSE and MAE average squared and absolute errors over all samples and
output coordinates, including grippers and static-arm dimensions.
With each output centered by its training mean $\bar Y_k$, we use
\begin{equation}
R^2=1-\frac{\sum_{i,k}(\hat Y_{ik}-Y_{ik})^2}
{\sum_{i,k}(Y_{ik}-\bar Y_k)^2}.
\end{equation}
This is variance-weighted multi-output $R^2$, not a simple average of
per-joint scores. Absolute errors combine joint/gripper units and robot
dimensions, so $R^2$ also provides a normalized fit measure. Normalized
MSE equals $1-R^2$ here, including after task macro-averaging, and is
omitted as redundant. No cross-episode confidence intervals were computed.

\end{document}